\pdfoutput=1
\documentclass{article}
\usepackage{preprint,times}

\usepackage[hidelinks]{hyperref}
\usepackage{url}

\usepackage{graphicx}
\usepackage{booktabs}
\usepackage{multirow}
\usepackage[table]{xcolor}
\usepackage{amsmath}
\usepackage{amssymb}
\usepackage{bm}
\usepackage{pifont}
\usepackage{enumitem}
\usepackage{listings}
\usepackage{placeins}
\usepackage{caption}
\usepackage{subcaption}
\usepackage{wrapfig}

\newcommand{\rev}[1]{#1}
\newcommand{\revb}[1]{#1}

\newcommand{\lrbench}{LR-Bench}
\newcommand{\lrimg}{LR-Bench$^{\text{Img}}$}
\newcommand{\lrvid}{LR-Bench$^{\text{Vid}}$}

\title{LR-Bench: Diagnosing and Mitigating Left-Right Confusion in MLLMs for Human-Centric Spatial Understanding}

\author{Jiahang Zhang$^{1}$, \ Yushuo Guan$^{2}$, \ Yuanxing Zhang$^{2}$, \ Shuai Yang$^{1}$, \ Jiaying Liu$^{1}$ \\
$^{1}$Wangxuan Institute of Computer Technology, Peking University \\
$^{2}$KlingAI Research}

\begin{document}

\maketitle

\begin{abstract}
Human subject-centered left-right (LR) discrimination, i.e., answering ``which is \emph{his} left hand'' in the depicted person's own frame of reference (FoR) rather than in screen coordinates, is a fundamental capability for human-centric vision-language applications. We find that current multimodal large language models (MLLMs) fail at this task in a systematic way. Most open-source models score near chance, and for most mirror pairs their prediction stays the same after the input is horizontally flipped, which means the errors are systematic rather than random. To diagnose this failure, we introduce \textbf{\lrbench}, a benchmark of 8,048 human-annotated binary QA pairs over 2,942 in-the-wild images and 1,809 video clips, spanning appearance, action \& pose, spatial relation, and temporal dynamics, and evaluated with binary accuracy, a mirror-paired consistency score, and an LLM-judged caption protocol. Beyond evaluation, we propose \textbf{Spatial Latent Prompt (SLP)}, a plug-in that injects an input-derived human structural prior, a Mesh-Derived Part Map from an off-the-shelf mesh recovery model, into frozen visual tokens through learnable part embeddings and a person-relative positional channel. With fewer than 0.1M trainable parameters and a frozen backbone, SLP improves three MLLM backbones by 36.9--48.7 points on images and 27.9--35.8 points on videos, and clearly outperforms full-parameter SFT and LoRA trained on the same data. The gain therefore comes from how the structural prior is represented and injected, not simply from in-domain supervision. SLP thus establishes a lightweight, parameter-efficient paradigm for human-centric spatial perception in MLLMs.
\end{abstract}

\section{Introduction}
\label{sec:intro}
Human-centric spatial understanding is a fundamental topic in visual perception, and human subject-centered left-right (LR) discrimination is one of its most basic yet challenging components. Unlike viewer-centric spatial perception (e.g., ``on the left side of the image''), subject-centered LR understanding requires anchoring spatial semantics in the human subject's own frame of reference (FoR) (e.g., ``\emph{his} left hand''). It matters for human-centric generation, sports analysis, healthcare, and embodied instruction following; e.g., LR hallucinations in MLLM captions become noisy supervision for human-centric generative models~\citep{PartConcepts}.

\begin{figure}[t]
    \centering
    \includegraphics[width=0.95\textwidth]{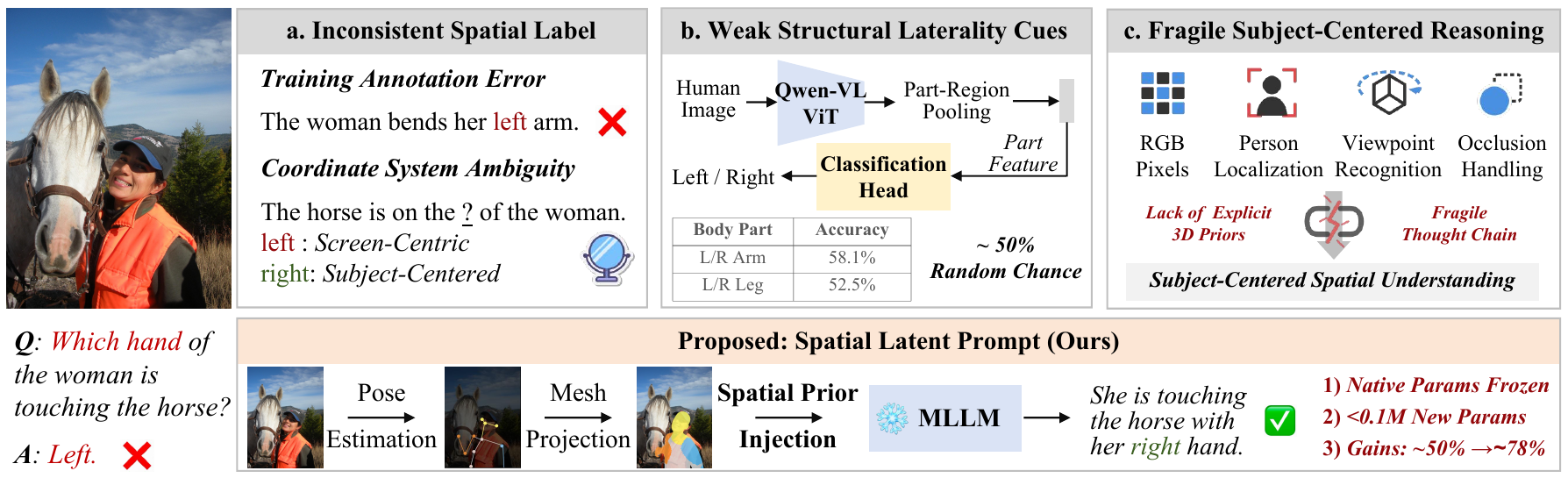}
   \caption{Analysis of human subject-centered LR confusion in MLLMs. Ambiguous LR references, weak laterality cues in visual representations, and fragile subject-centered reasoning jointly make this task challenging. SLP mitigates this issue by injecting human structural priors into frozen MLLM visual tokens.}
  \label{fig:teaser}
\end{figure}

Although humans switch between FoRs effortlessly, most leading MLLMs fail systematically on this task: on our benchmark, most open-source models score near the 50\% chance level, \rev{and for most mirror pairs their answer stays the same after the input is horizontally flipped, so a mirror-paired consistency score drops to 8--12\%, well below the 25\% expected from random guessing (Sec.~\ref{sec:diagnosis}). The errors are thus systematic rather than random, and they come from dataset priors and from answering in the viewer's frame.} As illustrated in Figure~\ref{fig:teaser}, we analyze three underlying causes:
1) \textbf{Inconsistent Spatial Labels} (Figure~\ref{fig:teaser}a): VQA and caption datasets mix viewer-centric labels (screen-left/right) with subject-centered (anatomical) conventions, so a phrase like ``the left side of this woman'' is ambiguous and produces contradictory supervision.
2) \textbf{Weak Structural Laterality Cues} (Figure~\ref{fig:teaser}b): A viewpoint-balanced linear probe on frozen Qwen3-VL-8B~\citep{bai2025qwen3vl} part features achieves near-chance accuracy, indicating that explicit anatomical laterality is not readily accessible from pretrained visual representations \revb{(probe details in Appendix~\ref{sec:app_probe})}.
3) \textbf{Fragile Subject-Centered Reasoning} (Figure~\ref{fig:teaser}c): Without an explicit prior about the body's 3D structure, the model must implicitly chain person localization, viewpoint recognition, and occlusion handling to infer laterality, a chain that collapses easily in the wild.
\rev{All three causes suggest the same remedy, namely providing the model with an explicit human structural prior.}

Previous visual-spatial benchmarks predominantly anchor spatial semantics to the viewer, to inanimate objects, or to the environment (Table~\ref{tab:benchmark_comparison}). \rev{Left-right confusion has only been touched on briefly, for example on synthetic object scenes where the FoR is given in the prompt~\citep{zhang2025do}, or as one grounding sub-task in a general human-centric benchmark~\citep{liu2025human}. No existing benchmark focuses on subject-centered laterality of \emph{in-the-wild humans} in both \emph{images and videos}, covers the temporal dynamics and person-relative \emph{spatial relations} that make the problem difficult, or uses a mirror-paired protocol to separate real subject-centered reasoning from dataset priors, and none proposes a solution (Sec.~\ref{sec:related_benchmarks}).}

To bridge this gap, we introduce \textbf{\lrbench}, a benchmark dedicated to human subject-centered LR discrimination: 8,048 QA pairs from 4,751 sources (3,299 image and 4,749 video QA pairs) across four question types, with every label assigned by human annotators and the label distribution balanced. \rev{We evaluate with binary accuracy, a \emph{Mirror-Consistency Score} that adapts the flip-paired protocol of FlipEval~\citep{ma2025_3dsrbench} to subject-centered laterality, and an LLM-judged caption protocol.} We then propose \textbf{Spatial Latent Prompt (SLP)}, a plug-in that injects an input-derived human structural prior, a \emph{Mesh-Derived Part Map} (MPM) rendered from an off-the-shelf mesh recovery model, into the visual tokens of a frozen MLLM through learnable part embeddings (a semantic channel) and a person-relative positional encoding for background tokens (a positional channel). Across three backbones, SLP improves accuracy by 36.9--48.7 points on images and 27.9--35.8 points on videos with fewer than 0.1M trainable parameters. \rev{Notably, full-parameter SFT and LoRA trained on the \emph{same} LR data reach only 59--62\%, compared with 79\% for SLP, which shows that the gain comes from how the structural prior is represented and injected rather than from in-domain supervision.} Our contributions are:

\begin{itemize}[leftmargin=0.5em]
\item We introduce \textbf{LR-Bench}, a benchmark explicitly designed to diagnose and evaluate human subject-centered LR awareness in MLLMs. Spanning diverse image and video sources across varied scenarios, it provides high-quality, multi-dimensional QA pairs and introduces robust evaluation protocols for comprehensive assessment.
    
\item Methodologically, we propose a lightweight plug-in method as \textbf{Spatial Latent Prompt (SLP)}. SLP first derives novel Mesh-Derived Part Map representations, indicating subject-centered spatial layout, and then injects them into visual tokens as latent prompts through dual semantic-position encodings, to enable LR awareness in MLLMs.
    
\item Extensive evaluations on LR-Bench reveal that current MLLMs suffer from serious LR confusion in subject-centered discrimination. In contrast, SLP brings significant improvements across three different backbones with minimal training and parameter (\revb{$<$0.1M}) cost.
\end{itemize}

\begin{table}[t]
    \centering
    \caption{Comparison of \lrbench{} with existing spatial understanding benchmarks. ``Subject-centric'' means left/right is defined in the depicted subject's own frame.}
    \label{tab:benchmark_comparison}
    \resizebox{\textwidth}{!}{
    \begin{tabular}{llcll}
        \toprule
        \textbf{Benchmark} & \textbf{Modality} & \textbf{Data Scale} & \textbf{FoR} & \textbf{Core Spatial Focus} \\
        \midrule
        EgoOrientBench~\citep{jung2025right} & Image & 8,365 images & Viewer-centric & Object orientation \\
        \rev{3DSRBench~\citep{ma2025_3dsrbench}} & \rev{Image} & \rev{2,772 QAs (flip-paired)} & \rev{Camera-centric} & \rev{3D location / orientation / height} \\
        DORI~\citep{tasnim2026seeing} & Image & 13,652 images / 33,656 QAs & Object-centric & Object orientation \\
        COMFORT~\citep{zhang2025do} & Image (synthetic) & 1,220 images & Multiple FoRs & FoR \& cross-lingual ambiguities \\
        VSI-Bench~\citep{yang2024think} & Video & 288 videos / 5,060 QAs & Environment-centric & General visual-spatial intelligence \\
        SpatialBench~\citep{xu2025spatialbench} & Video & 117 videos / 3,193 QAs & Environment-centric & Hierarchical spatial cognition \\
        \rev{Human-MME~\citep{liu2025human}} & \rev{Image} & \rev{LR as a sub-task} & \rev{Subject-centric (grounding)} & \rev{General human-centric understanding} \\
        \midrule
        \rowcolor{gray!10} \textbf{\lrbench{} (Ours)} & \textbf{Image \& Video} & \textbf{4,751 sources / 8,048 QAs} & \textbf{Subject-centric} & \textbf{Subject-centered LR understanding} \\
        \bottomrule
    \end{tabular}
    }
\end{table}

\section{Related Work}

\subsection{Spatial Understanding in MLLMs}
\label{sec:rw_spatial_understanding}
Modern MLLMs achieve strong general vision-language performance~\citep{tsimpoukelli2021multimodal,alayrac2022flamingo,li2023blip2,liu2023llava,instructblip,bai2023qwenvl}, yet persistently struggle with spatial understanding such as compositional relations and fine-grained localization~\citep{yuksekgonul2023bags,liu2023visual,kamath2023whatsup}. Existing works strengthen spatial grounding via region-level alignment, pixel-level grounding, or explicit 3D-scene supervision~\citep{li2022grounded,peng2024grounding,chen2024spatialvlm,cheng2024spatialrgpt,li2024mvbench,liu2024oryx,hong2025motionbench}. Human-centric LR discrimination is a distinct subject-centered challenge: the same image location denotes opposite anatomical sides depending on body orientation, viewpoint, and occlusion, so general 3D scene reasoning is insufficient.

\rev{SLP is related to methods that add small learnable inputs to a frozen VLM. PIN~\citep{dorkenwald2024pin} inserts a learned, input-independent positional prompt into frozen visual features to enable localization, and SpatialVLM and SpatialRGPT~\citep{chen2024spatialvlm,cheng2024spatialrgpt} feed depth or 3D-scene cues as extra inputs. Different from them, the prompt in SLP is \emph{input-conditioned}, derived from a human mesh for each image, and \emph{anatomically structured}, encoding part identity and person-relative position instead of a global positional bias.}

\subsection{Visual-Spatial Intelligence Benchmarks}
\label{sec:related_benchmarks}
As summarized in Table~\ref{tab:benchmark_comparison}, most spatial benchmarks~\citep{tasnim2026seeing,jung2025right,kamath2023whatsup,yang2024think,ma2025_3dsrbench} anchor coordinates to the observer's screen (\textit{viewer-centric}), to the canonical orientation of rigid objects (\textit{object-centric}), or to the environment (\textit{environment-centric}). Human anatomical laterality is fundamentally different: rigid objects have lateral components bound to a canonical orientation, whereas the articulated human body has limbs that cross the midline or become occluded, so LR discrimination requires part-level grounding under pose, occlusion, and viewpoint variation.

\rev{A few works touch on human laterality. COMFORT~\citep{zhang2025do} reports that models struggle to adopt an intrinsic FoR when asked to, but on synthetic scenes that relate an object to a reference object, with the FoR given in the prompt. Human-MME~\citep{liu2025human} is a general human-centric benchmark whose LR items are grounding-based, asking the model to localize a named part such as the left hand instead of answering a natural LR question. The concurrent MirrorQA~\citep{liu-etal-2026-mirrorqa} studies subject-centered left-right questions on still images. In contrast, \lrbench{} focuses on subject-centered LR discrimination of in-the-wild humans in both \emph{images and videos}. It includes temporal dynamics, which only video can express, and person-relative \emph{spatial relations} to external objects, is stratified by visibility, viewpoint, and person count, comes with a mirror-paired protocol, and, unlike all of the above, is paired with a token-level mitigation method. Paired scoring itself is not new: FlipEval~\citep{ma2025_3dsrbench} pairs each question with its horizontally flipped version to remove laterality priors, and CircularEval~\citep{liu2024mmbench} counts an item as correct only if all permuted variants are answered correctly. Our Mirror-Consistency Score applies this idea to subject-centered human laterality and, together with the same-answer rate, uses it to explain why models fail (Sec.~\ref{sec:diagnosis}).}

\section{LR-Bench: Benchmarking Subject-Centered LR Discrimination}
\label{sec:benchmark}

\begin{figure}[t]
    \centering
    \includegraphics[width=0.97\textwidth]{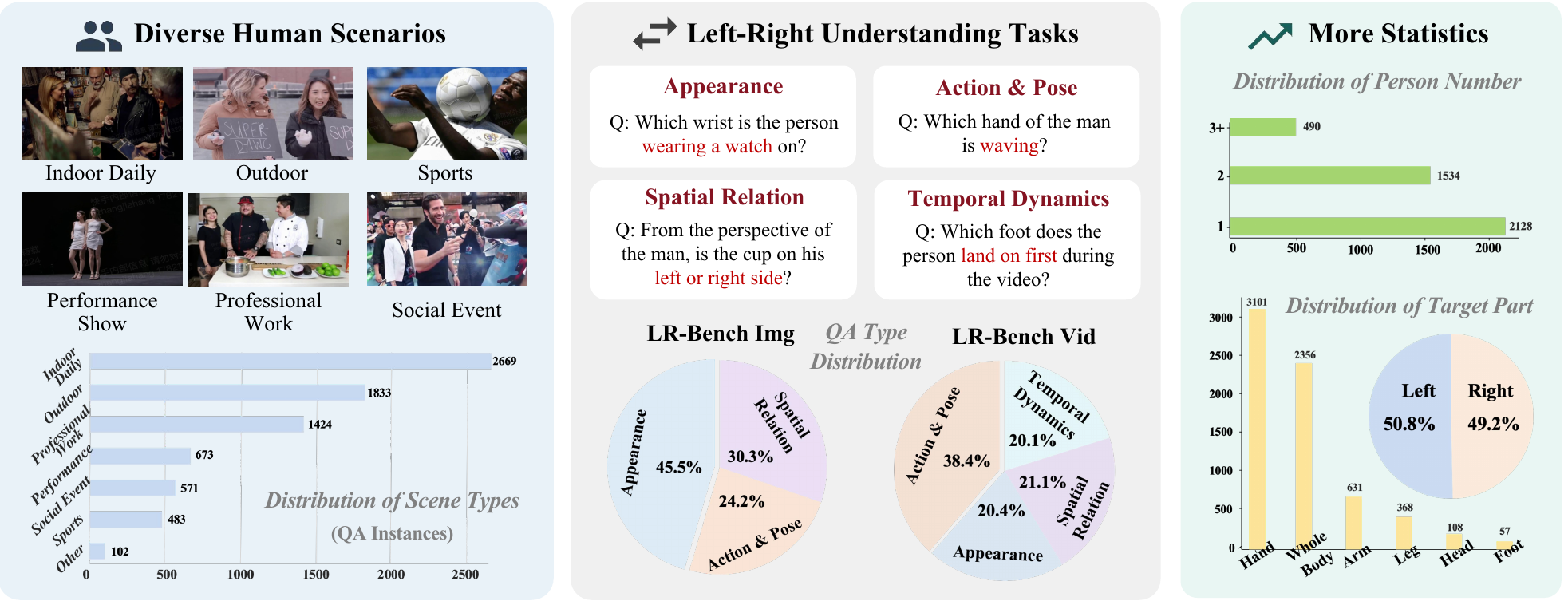}
   \caption{Overview of \lrbench. The benchmark covers image and video sources, four LR question types, and diverse human scenarios, with all annotations following the subject-centered FoR rather than screen coordinates.}
  \label{fig:benchmark}
\end{figure}

\subsection{Benchmark Overview}
\label{sec:bench_overview}
\lrbench{} comprises \textbf{8,048 QA pairs} over \textbf{4,751 sources}, split into \lrimg{} (2,942 images, 3,299 QA pairs) and \lrvid{} (1,809 video clips, 4,749 QA pairs). All annotations follow the subject-centered FoR: left and right are defined from the target human subject, not the observer. Every question has a binary left/right ground truth and belongs to one of four categories:
\textbf{Appearance (Appear.)}, grounding a visible attribute to the correct side (\textit{``Which wrist is the person wearing a watch on?''});
\textbf{Action \& Pose (A\,\&\,P)}, identifying which limb performs an action or pose (\textit{``Which hand of the man is waving?''});
\textbf{Spatial Relation (Spatial)}, localizing an object or another person in the target's FoR (\textit{``From the perspective of the man, is the cup on his left or right side?''});
\textbf{Temporal Dynamics (Temporal, video only)}, tracking LR-specific changes over time (\textit{``Which foot does the person land on first?''}).
\rev{We deliberately keep the answer space binary. Chance performance is then exactly 50\%, the mirror-paired protocol below is well defined, and annotation stays unambiguous, since questions whose true answer would be ``both'' or ``neither'' are removed during curation. \lrbench{} is therefore a focused test of laterality discrimination, which general human-centric benchmarks only report as part of aggregate scores.}

\subsection{Data Curation Pipeline}
\noindent\textbf{Source collection.}
We collect 1,809 video clips and 2,942 images from public datasets and the data releases of prior work~\citep{HOIGen,zheng2024PKUDyMVHumans,STAR,li2024mvbench,hong2025motionbench,xing2025caprl,schuhmann2021laion}, stratified by body visibility, camera viewpoint, person count, and scene type. SLP's training data (Sec.~\ref{sec:training}) is drawn from disjoint source pools.

\noindent\textbf{Question pre-generation without answers.}
For each source, Qwen3-VL-235B-A22B~\citep{bai2025qwen3vl} proposes candidate LR questions \emph{without answers}. This filters sources lacking salient LR content and reduces annotator workload, while no model-produced laterality judgment enters the ground truth. \rev{The candidates only serve as a starting point. About 70\% of the final questions were rewritten or newly written by annotators, and every answer is given by a human.}

\noindent\textbf{Two-pass human annotation.}
First-pass annotators (i) remove incorrect or hallucinated questions, (ii) remove ambiguous questions lacking a prominent LR feature or whose answer would be ``both''/``neither'', (iii) add LR questions missed by pre-generation, and (iv) rewrite phrasing to be unambiguously subject-centered (``the man's left hand'', not ``the hand on the left''), then assign the label. A second, independent annotator then re-answers and re-checks every item. \rev{The two passes agree on 94\% of the items, and the disagreements are resolved by a further check.}

\subsection{Benchmark Statistics}
\label{sec:bench_stats}
Video clips range from 2\,s to 1\,min (over 90\% shorter than 20\,s), yielding 2.63 QA pairs per source versus 1.12 for \lrimg. As shown in Figure~\ref{fig:benchmark}, the benchmark spans varied scenes (predominantly \textit{indoor daily} and \textit{outdoor}), camera viewpoints (front 48.6\%, side 41.1\%, other 10.3\%), a wide range of person counts and queried targets (most frequently \textit{hand} and \textit{whole body}), and balanced labels (50.8\% left vs.\ 49.2\% right). \rev{These attributes are used again in Sec.~\ref{sec:robustness} to analyze where the gains of SLP come from.}

\subsection{Evaluation Protocols and Metrics}
\label{sec:bench_eval}
\noindent\textbf{1) LR binary QA accuracy} over all QA pairs, where chance is 50\%.

\noindent\textbf{2) Mirror-Consistency Score (MCS) \rev{and same-answer rate}.}
Accuracy alone is insufficient: a model exploiting dataset priors (watches are usually on the left wrist) or answering in screen coordinates can score well above zero without following the subject's FoR. \rev{Following FlipEval~\citep{ma2025_3dsrbench}, we pair each item with its horizontally mirrored version. Mirroring swaps the subject's left and right, and hence the ground truth, while the question stays the same. As in CircularEval~\citep{liu2024mmbench}, an item is counted as correct only if both versions are answered correctly:} $\mathrm{MCS} = \frac{1}{N}\sum_{i} c_i \, c_i^{\mathrm{flip}}$, with $c_i, c_i^{\mathrm{flip}} \in \{0,1\}$ the correctness indicators. \rev{Two independent random guesses give an expected MCS of 25\%. This is a reference value rather than a lower bound, because two kinds of failures both score close to zero: a model that answers from image-independent priors gives the \emph{same} answer to both versions and is correct on exactly one, while a model that answers in the viewer's frame is wrong on \emph{both} whenever the subject faces the camera. To tell them apart, we also report the \emph{same-answer rate}, the fraction of mirror pairs that receive the same answer, which reflects prior-driven, mirror-\emph{invariant} answering. The task instead requires a high MCS and a low same-answer rate.}

\noindent\textbf{3) Caption-based evaluation.}
To test whether LR perception carries over to open-ended generation, we prompt each model for a detailed human-centric caption with explicit LR details (Appendix~\ref{sec:app_eval_details}) and use an LLM judge to label each benchmark QA pair against the caption as \textit{correct}, \textit{wrong}, or \textit{not mentioned}. With counts $N_{\mathrm{c}}, N_{\mathrm{w}}, N_{\mathrm{m}}$ ($|\mathcal{Q}| = N_{\mathrm{c}}+N_{\mathrm{w}}+N_{\mathrm{m}}$), \rev{we report $\mathrm{Coverage} = (N_{\mathrm{c}}+N_{\mathrm{w}})/|\mathcal{Q}|$, i.e., how often the caption mentions a side at all, and $\mathrm{Precision} = N_{\mathrm{c}}/(N_{\mathrm{c}}+N_{\mathrm{w}})$, i.e., how often the mentioned side is correct. The judge is Qwen3-235B-A22B~\citep{yang2025qwen3}, a \emph{text-only} LLM. It only sees the caption, the question, and the ground-truth answer, never the image. Judging is thus a different task from answering LR questions: it only checks whether the caption text agrees with the given answer and needs no visual LR ability, so even a model that fails on \lrbench{} would be an unbiased judge (and our judge is in any case a different model from the Qwen3-VL-235B-A22B baseline in Table~\ref{tab:lr_bench_full}).}

\section{Method}
\label{sec:method}

\begin{wrapfigure}{r}{0.52\textwidth}
    \vspace{-16pt}
    \centering
    \includegraphics[width=0.52\textwidth]{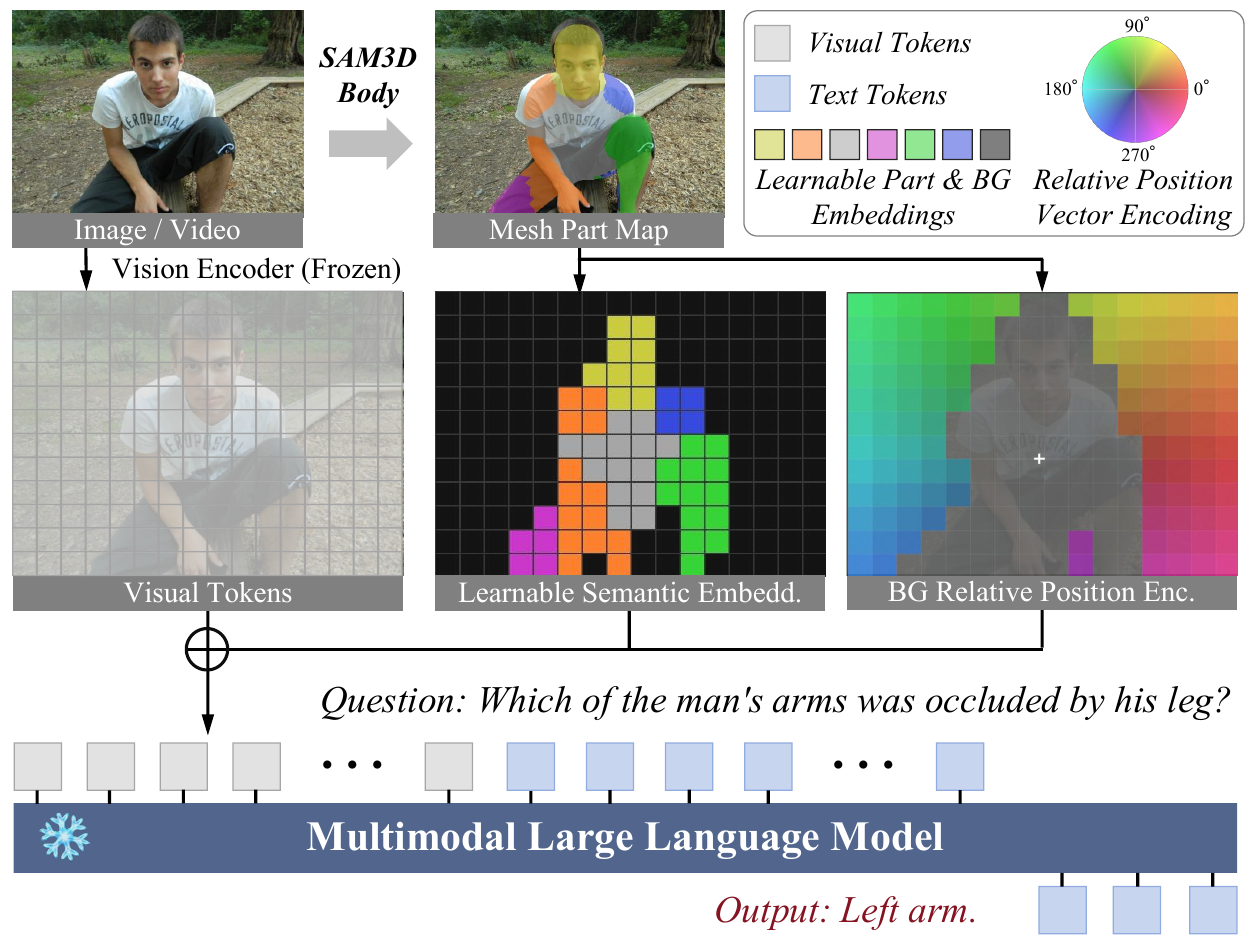}
   \caption{Overview of SLP: an MPM from off-the-shelf mesh recovery is injected into frozen visual tokens via a semantic channel (part embeddings) and a positional channel (person-relative offsets for background tokens).}
  \label{fig:framework}
  \vspace{-12pt}
\end{wrapfigure}

As analyzed in Sec.~\ref{sec:intro}, LR confusion stems primarily from the absence of explicit human structural priors in pretrained visual representations, compounded by noisy LR supervision. We address both with \textbf{Spatial Latent Prompt (SLP)}, which injects part-identity information into the visual tokens of a frozen backbone (Figure~\ref{fig:framework}), trained on a curated LR dataset.

\subsection{Mesh-Derived Part Map as Spatial Prior}
\label{sec:part_map}
The central design question is \emph{which} representation of human structure to inject. \textbf{Human parsing maps}~\citep{khirodkar2024sapiens,yang2024deep} are dense, \revb{but in their label taxonomy clothing categories (``upper clothes'', ``pants'') take precedence over limb categories on covered regions, so anatomical LR labels are unavailable exactly where limbs are covered by clothing or leave the frame, which is the common case in the wild (Appendix~\ref{sec:app_matched_repr})}. \textbf{Pose keypoint heatmaps} carry explicit LR semantics (L\_wrist, R\_wrist) and are robust to occlusion, but their sparse keypoints do not align with the dense token grid. Our \textbf{Mesh-Derived Part Map (MPM)} combines the strengths of both: dense coverage, explicit anatomical LR semantics, and improved handling of partial occlusion through a 3D body prior.

\noindent\textbf{Construction.}
We run an off-the-shelf human mesh recovery model, SAM3D-Body~\citep{yang2026sam3dbody}, accelerated with Fast SAM3D-Body~\citep{yang2026fast}. \revb{The recovered laterality is reliable in practice: a manual inspection of 200 random images found no left/right inversion, and SLP is robust to the residual local imprecision (Appendix~\ref{sec:app_prior_sensitivity}).} Each mesh vertex is pre-assigned to one of six foreground part categories, i.e., head, torso, left/right arm (shoulder to wrist), and left/right leg (hip to ankle). We project the labeled mesh onto the image plane and label uncovered pixels as \emph{background}, giving a pixel-level part map $M \in \{0,\ldots,6\}^{H_m \times W_m}$ \rev{with $K=7$ categories in total. For videos, we apply the same procedure \emph{independently} to each of the 16 frames fed to the MLLM. Since laterality is defined per person and per frame, no cross-frame identity tracking is needed. When several people appear in a frame, their part maps are merged into one frame-level MPM in decreasing order of mask area. We do not select a ``target'' person, so the MPM carries no information about which person the question refers to; the MLLM has to identify the queried person from the question and the visual content, exactly as the baseline does (Appendix~\ref{sec:app_video_mpm}).}

\noindent\textbf{MPM is a structural prior, not answer leakage.}
Because the MPM encodes anatomical left/right regions, one may ask whether it leaks the answer. It does not. \textit{(i)} It is an input-derived feature computed on-the-fly at inference by an off-the-shelf model, available for any unseen sample at deployment, like the depth or 3D-scene cues of prior spatial VLMs~\citep{chen2024spatialvlm,cheng2024spatialrgpt}; \rev{no test-time ground truth or benchmark annotation is used anywhere in the pipeline, including the identity of the queried person.} \textit{(ii)} It supplies the \emph{frame of reference}, i.e., where the subject's left and right sides are and hence which way the subject faces, but nothing about the queried content (which wrist bears the watch, where the cup is, what happens first); the model must still perceive the target and bind it to the correct side. \rev{For Spatial-Relation questions, the MPM says nothing about the external object, but the facing direction it provides is what allows a screen-space offset to be converted into a subject-centered one. This is why the semantic channel alone already helps on this category (Sec.~\ref{sec:ablation}).} \textit{(iii)} Merely exposing the same L/R labels as visual prompts yields only marginal gains (Sec.~\ref{sec:source_of_gain}); the benefit comes from \emph{how} the prior is injected.

\subsection{SLP: Dual Semantic-Position Encoding}
\label{sec:slp}
SLP adds two channels to the visual tokens, a \textbf{semantic channel} encoding body-part identity and a \textbf{positional channel} that re-expresses background tokens relative to the human. For the $i$-th visual token $\mathbf{v}_i \in \mathbb{R}^D$,
\begin{equation}
\hat{\mathbf{v}}_i = \mathbf{v}_i + \boldsymbol{\delta}^{\mathrm{sem}}_i + \boldsymbol{\delta}^{\mathrm{pos}}_i, \quad i = 1, \ldots, N.
\label{eq:injection}
\end{equation}

\noindent\textbf{1) Part weights with lateral sharpening.}
For each token we average-pool the MPM over its receptive patch to obtain an occupancy vector $\mathbf{w}_i \in \Delta^{K}$ whose $k$-th entry is the fraction of the patch covered by category $k$ (background included). Tokens on body-part boundaries mix a lateral part (L/R arm or leg) with non-lateral regions, diluting the laterality signal. \rev{Let $\mathcal{L} = \{\text{L-arm}, \text{R-arm}, \text{L-leg}, \text{R-leg}\}$ denote the lateral categories. Whenever a token contains any lateral part, we keep only the lateral weights and renormalize them:}
\begin{equation}
\tilde{w}_{ik} =
\begin{cases}
w_{ik}\,\mathbb{I}[k \in \mathcal{L}] \,/\, \textstyle\sum_{k' \in \mathcal{L}} w_{ik'}, & \text{if } \sum_{k' \in \mathcal{L}} w_{ik'} > 0,\\[2pt]
w_{ik}, & \text{otherwise.}
\end{cases}
\label{eq:sharpen}
\end{equation}
\rev{This step has no parameters, and tokens that contain only head, torso, or background are left unchanged.}

\noindent\textbf{2) Part-aware semantic encoding.}
With $K$ learnable part embeddings $\mathbf{E} \in \mathbb{R}^{K \times D}$ \rev{(one per category including background)}, $\boldsymbol{\delta}^{\mathrm{sem}}_i = \tilde{\mathbf{w}}_i\,\mathbf{E}$. $\mathbf{E}$ is zero-initialized so that training starts from the unmodified backbone and the prior is introduced gradually.

\noindent\textbf{3) Person-relative position encoding for background tokens.}
Native token positions are expressed in absolute image coordinates, agnostic to where the human is. We instead re-express each background token's position relative to the centroid $(\bar{r}, \bar{c})$ of all foreground (human) tokens: with $(r_i, c_i) \in [0,1]^2$ the token's normalized coordinates, the offset $\boldsymbol{\rho}_i = (r_i-\bar{r},\, c_i-\bar{c})$ is encoded with a sinusoidal basis $\gamma(\cdot)$ ($L{=}4$ bands per axis, see Appendix~\ref{sec:app_bg_pos_encoding}) and projected by a learnable linear layer:
\begin{equation}
\boldsymbol{\delta}^{\mathrm{pos}}_i = \mathbf{W}_{\mathrm{pos}}\,\gamma(\boldsymbol{\rho}_i) \;\text{ for background tokens}, \qquad \boldsymbol{\delta}^{\mathrm{pos}}_i = \mathbf{0} \;\text{ for foreground tokens}.
\label{eq:pos}
\end{equation}
This translates the image-plane axes to the person centroid rather than rotating into the anatomical frame, while laterality itself comes from the semantic channel. \rev{In total, $\mathbf{E}$ ($7{\times}D$) and $\mathbf{W}_{\mathrm{pos}}$ ($16{\times}D$ plus a bias) have fewer than 0.1M parameters for $D$ up to 4096.}

\subsection{Training Data and Strategy}
\label{sec:training}
Each training sample is an image or clip, its MPM, and an LR QA pair. Training and \lrbench{} sources are disjoint at the \emph{source} level (Appendix~\ref{sec:app_data_separation}). Because model-generated LR labels are themselves noisy, we build two complementary subsets.
\textbf{Diverse natural QAs ($\sim$50K):} we draw pose-grounded visual prompts (e.g., blue/red boxes over left/right limbs) as cues and prompt Gemini~3.1~Pro~\citep{google2026gemini3} to write LR questions and answers, keeping only high-confidence samples.
\textbf{Clean templated QAs ($\sim$70K):} a single pose-grounded box on a body part with the template ``Which body part is highlighted by the box?'' and an answer such as ``\textit{left} knee'', providing clean LR supervision at scale.
We freeze the visual encoder, connector, and LLM and train only $\mathbf{E}$ and $\mathbf{W}_{\mathrm{pos}}$ ($<$0.1M parameters, $<$0.001\% of the backbone). \rev{One adapter is trained for each backbone. Since SLP only depends on the spatial layout of visual tokens, the same design applies to backbones with different token grids. As the trainable parameters are zero-initialized, a relatively large learning rate ($10^{-2}$) is stable and speeds up convergence.}

\section{Experiments}
\label{sec:exp}

\subsection{Setup}
\label{sec:setup}
We apply SLP to Qwen3-VL-8B~\citep{bai2025qwen3vl}, InternVL3.5-8B~\citep{wang2025internvl35advancingopensourcemultimodal}, and GLM-4.1V-9B~\citep{vteam2025glm45vglm41vthinkingversatilemultimodal}, training one adapter per backbone for 2 epochs with AdamW (learning rate $10^{-2}$, batch size 192, warm-up ratio 0.05). All models take one image or 16 uniformly sampled frames and are asked to output the option directly (Appendix~\ref{sec:app_eval_details}). The other MLLMs are evaluated zero-shot.

\begin{table}[t]
  \centering
  \caption{LR binary QA accuracy (\%) on \lrbench. Video inputs are 16 uniformly sampled frames, and chance is 50\%.}
  \label{tab:lr_bench_full}
  \resizebox{0.80\textwidth}{!}{
  \begin{tabular}{l ccccc cccc}
    \toprule
    \multirow{2.5}{*}{Model} & \multicolumn{5}{c}{\lrvid} & \multicolumn{4}{c}{\lrimg} \\
    \cmidrule(lr){2-6} \cmidrule(lr){7-10}
    & Overall & Appear. & A\,\&\,P & Spatial & Temporal & Overall & Appear. & A\,\&\,P & Spatial \\
    \midrule
    \multicolumn{10}{l}{\color{gray}\textit{Closed-source models}} \\
    Gemini-3-Flash~\citep{google2026gemini3}    & 61.30 & 70.76 & 64.33 & 52.90 & 54.71 & 70.35 & 73.47 & 64.83 & 70.10 \\
    Gemini-2.5-Pro~\citep{team2024gemini}  & 53.02 & 61.23 & 55.99 & 37.50 & 50.73& 54.53 & 61.00 & 59.82 & 40.60 \\
    \revb{GPT-5.6 Luna~\citep{openai2026gpt56}} & \revb{59.36} & \revb{63.02} & \revb{61.53} & \revb{47.70} & \revb{63.70} & \revb{67.51} & \revb{67.80} & \revb{62.83} & \revb{70.80} \\
    \midrule
    \multicolumn{10}{l}{\color{gray}\textit{Open-source models}} \\
    Qwen3-VL-32B~\citep{bai2025qwen3vl}    & 54.31 & 57.64 & 65.04 & 25.50 & 60.56 & 44.68 & 55.80 & 54.57 & 20.10 \\
    Qwen3-VL-235B-A22B~\citep{bai2025qwen3vl}  & 57.89 & 62.60 & 71.18 & 27.30 & 59.73 & 51.59 & 66.93 & 60.95 & 21.10 \\
    MiniCPM-V-4.5~\citep{yu2025minicpmv45cookingefficient}   & 48.26 & 51.65 & 53.32 & 32.10 & 52.09 & 39.50 & 45.53 & 45.93 & 25.30 \\
    LLaVA-OV-1.5-8B~\citep{LLaVA-OneVision-1.5}   & 47.69 & 34.50 & 60.27 & 30.90 & 54.60 & 37.04 & 39.47 & 45.81 & 26.40 \\
    Ovis2.5-9B~\citep{lu2025ovis25technicalreport}   & 48.37 & 56.30 & 52.27 & 26.70 & 55.54 & 42.68 & 51.20 & 51.94 & 22.50 \\
    MiMo-VL-7B-SFT~\citep{coreteam2025mimovltechnicalreport} & 49.80 & 47.73 & 59.73 & 26.10 & 57.74 & 43.86 & 54.07 & 51.94 & 22.10 \\
    InternVL3.5-14B~\citep{wang2025internvl35advancingopensourcemultimodal} & 49.08 & 62.09 & 52.82 & 32.40 & 46.23 & 46.68 & 58.93 & 52.19 & 23.90 \\
    \midrule
    \multicolumn{10}{l}{\color{gray}\textit{Frozen backbones with SLP}} \\
    Qwen3-VL-8B~\citep{bai2025qwen3vl}     & 50.16 & 54.96 & 60.05 & 25.00 & 52.72 & 41.68 & 51.67 & 51.19 & 19.10 \\
    \quad + \textbf{SLP (Ours)}    & \textbf{78.69} & \textbf{84.09} & \textbf{86.74} & \textbf{71.20} & \textbf{65.69} & \textbf{79.48} & \textbf{81.47} & \textbf{84.36} & \textbf{72.60} \\
    InternVL3.5-8B~\citep{wang2025internvl35advancingopensourcemultimodal}     & 50.68 & 60.23 & 54.68 & 28.70 & 56.38 & 42.38 & 52.60 & 47.81 & 22.70 \\
    \quad + \textbf{SLP (Ours)}    & \textbf{78.54} & \textbf{86.67} & \textbf{89.53} & \textbf{61.50} & \textbf{67.15} & \textbf{79.23} & \textbf{84.33} & \textbf{89.36} & \textbf{62.76} \\
    GLM-4.1V-9B~\citep{vteam2025glm45vglm41vthinkingversatilemultimodal}     & 41.44 & 44.73 & 50.74 & 23.20 & 39.44 & 31.71 & 38.87 & 35.04 & 18.30 \\
    \quad + \textbf{SLP (Ours)}    & \textbf{77.24} & \textbf{84.50} & \textbf{87.12} & \textbf{65.30} & \textbf{63.49} & \textbf{80.45} & \textbf{82.87} & \textbf{86.11} & \textbf{72.30} \\
    \bottomrule
  \end{tabular}
  }
\end{table}

\subsection{Main Results on \lrbench}
\label{sec:main_results}
\noindent\textbf{Existing MLLMs fail at subject-centered LR discrimination.}
In Table~\ref{tab:lr_bench_full}, most open-source models, including the 235B-parameter Qwen3-VL, are within a few points of chance on both subsets, \rev{and scaling up helps little (Qwen3-VL-32B vs.\ 235B: 54.3 vs.\ 57.9 on videos)}. Gemini-3-Flash is the strongest zero-shot model, yet it reaches only 61.3\% on videos.

\noindent\textbf{Spatial Relation is systematically \emph{below} chance.}
\rev{For all open-source models, Spatial-Relation accuracy is between 18\% and 33\%, far below chance. The models answer in the \emph{viewer's} frame, which is the mirror image of the subject's frame when the subject faces the camera, and are therefore consistently wrong in such cases. Simply flipping the answers would not fix this, because Appearance and Action\,\&\,Pose are \emph{above} chance for the same models.}

\noindent\textbf{SLP yields large and consistent gains.}
SLP adds 27.9--35.8 points on \lrvid{} and 36.9--48.7 on \lrimg, \rev{raising the 8--9B models from 32--51\% to 77--80\% overall, higher than all zero-shot models including Gemini-3-Flash and Qwen3-VL-235B.} Appearance and Action\,\&\,Pose exceed 80\% on all three backbones, \rev{Spatial Relation improves from 18--29\% to 62--73\%, and Temporal Dynamics, which SLP does not directly target, still gains 11--24 points.}

\subsection{Diagnosis: Models Are Mirror-Invariant, Not Merely Inaccurate}
\label{sec:diagnosis}
\begin{table}[t]
\begin{minipage}[t]{0.46\textwidth}
    \centering
    \caption{\rev{Mirror-paired analysis on \lrvid{} (\%).}}
    \label{tab:mirror_decomp}
    \resizebox{\linewidth}{!}{
    \begin{tabular}{l cc cc}
        \toprule
        Model & Acc & Acc$^{\mathrm{flip}}$ & MCS$\uparrow$ & Same answer$\downarrow$ \\
        \midrule
        Qwen3-VL-8B & 50.16 & 29.29 & 9.18 & 61.09 \\
        \quad + \textbf{SLP} & \textbf{78.69} & \textbf{70.29} & \textbf{59.21} & \textbf{30.55} \\
        InternVL3.5-8B & 50.68 & 32.66 & 8.11 & 67.13 \\
        \quad + \textbf{SLP} & \textbf{78.54} & \textbf{72.71} & \textbf{60.39} & \textbf{30.47} \\
        GLM-4.1V-9B & 41.44 & 34.79 & 11.98 & 52.26 \\
        \quad + \textbf{SLP} & \textbf{77.24} & \textbf{70.84} & \textbf{58.52} & \textbf{31.04} \\
        \bottomrule
    \end{tabular}}
\end{minipage}\hfill
\begin{minipage}[t]{0.51\textwidth}
    \centering
    \caption{Ablation of the semantic (SE) and positional (PE) channels on \lrvid{} with Qwen3-VL-8B. Accuracy (\%).}
    \label{tab:ablation_se_pe}
    \resizebox{\linewidth}{!}{
    \begin{tabular}{cc ccccc}
        \toprule
        SE & PE & Overall & Appear. & A\,\&\,P & Spatial & Temporal \\
        \midrule
        & & 50.16 & 54.96 & 60.05 & 25.00 & 52.72 \\
        \checkmark & & 74.67 & 81.30 & 83.89 & 63.00 & 62.55 \\
        \checkmark & \checkmark & \textbf{78.69} & \textbf{84.09} & \textbf{86.74} & \textbf{71.20} & \textbf{65.69} \\
        \bottomrule
    \end{tabular}}
\end{minipage}
\end{table}
\rev{Table~\ref{tab:mirror_decomp} reports the mirror-paired analysis described in Sec.~\ref{sec:bench_eval}. Without SLP, MCS is only 8--12\%, far \emph{below} the 25\% random reference, and the same-answer rate explains why. On 52--67\% of the mirror pairs, the model gives the \emph{same} answer to an image and its mirrored version, so the answer is decided by image-independent priors rather than by the subject's frame. Accordingly, accuracy on mirrored inputs drops to 29--35\%, because mirroring reverses these priors (a watch on the left wrist now appears on the right), so the near-50\% accuracy on the original inputs largely comes from priors. The remaining 25--36\% of pairs are wrong on both versions, which is what viewer-centric answering produces. With SLP, MCS increases to 59--60\% on all three backbones, the same-answer rate drops to about 30\%, and accuracy on mirrored inputs (70--73\%) becomes close to that on the original inputs, i.e., the model now changes its answer when the scene is mirrored.} Part of this consistency is inherited from the prior, which is recomputed on and thus flips with the mirrored input; the residual $\sim$30\% same-answer rate shows that SLP attenuates rather than eliminates the underlying priors.

\subsection{Where Does the Gain Come From?}
\label{sec:source_of_gain}
\rev{SLP is trained on 120K LR examples while the zero-shot baselines are not, so the overall gain mixes in-domain data, the structural prior, and the way the prior is injected. Two controlled experiments on Qwen3-VL-8B separate them.}

\begin{table}[t]
\centering
\begin{minipage}[t]{0.46\textwidth}
  \centering
  \caption{\rev{Controlling for training data (Qwen3-VL-8B). SFT and LoRA are trained on the \emph{same} 120K LR data without MPM. Overall accuracy (\%).}}
  \label{tab:sft_lora}
  \resizebox{\linewidth}{!}{
  \begin{tabular}{l c c c}
    \toprule
    Method & Trainable & \lrimg & \lrvid \\
    \midrule
    Frozen backbone & -- & 41.68 & 50.16 \\
    \quad + Full SFT & $\sim$8B & 59.02 & 60.25 \\
    \quad + LoRA & \revb{$\sim$21.8M} & 62.26 & 61.48 \\
    \quad + \textbf{SLP (Ours)} & \textbf{$<$0.1M} & \textbf{79.48} & \textbf{78.69} \\
    \bottomrule
  \end{tabular}}
\end{minipage}\hfill
\begin{minipage}[t]{0.52\textwidth}
  \centering
  \caption{Controlling for the interface (\lrvid, Qwen3-VL-8B): the same L/R labels supplied as visual prompts vs.\ latent injection. Accuracy (\%).}
  \label{tab:visual_prompt}
  \resizebox{\linewidth}{!}{
  \begin{tabular}{l c c c c c}
    \toprule
    Injection & Overall & Appear. & A\,\&\,P & Spatial & Temp. \\
    \midrule
    Box visual prompt & 53.11 & 53.00 & 60.22 & 38.30 & 55.13 \\
    Pose visual prompt & 51.59 & 56.82 & 52.88 & 38.40 & 57.64 \\
    MPM visual prompt & 57.32 & 60.74 & 64.33 & 41.20 & 57.32 \\
    \textbf{Latent (SLP)} & \textbf{78.69} & \textbf{84.09} & \textbf{86.74} & \textbf{71.20} & \textbf{65.69} \\
    \bottomrule
  \end{tabular}}
\end{minipage}
\end{table}

\noindent\textbf{Same data, no prior: SFT and LoRA plateau far below SLP (Table~\ref{tab:sft_lora}).}
\rev{Full-parameter SFT and LoRA (Appendix~\ref{sec:app_ft}) trained on the same data improve the frozen backbone by 17--21 points on images and 10--11 points on videos, reaching 59--62\%, while SLP reaches 79\% on both subsets. About \emph{half} of the gain of SLP therefore cannot be obtained from the data alone, even when all backbone weights are updated.}

\noindent\textbf{Same prior, different interface: visual prompts barely help (Table~\ref{tab:visual_prompt}).}
We render color-coded part boxes, skeletons, or the MPM itself as \emph{visual prompts} and feed them to the frozen backbone together with or instead of the original frames (reporting the better of the two). \revb{These baselines are entirely training-free: the prior is supplied purely through pixels and the backbone stays fully frozen.} These baselines see the \emph{same} L/R labels as SLP, only through pixels, yet gain at most about 7 points. \rev{Together with Table~\ref{tab:sft_lora}, this shows where the gain comes from: on \lrvid, training without the prior reaches 61\%, the prior without token-level injection reaches 57\%, and only injecting the prior into visual tokens reaches 79\%.}

\begin{table}[t]
\centering
\caption{\revb{Matched-interface comparison on Qwen3-VL-8B: the same mesh prior and the same 120K QA data, injected through \emph{trained} pixel-level interfaces (+LoRA, rank 8) vs.\ token-level latent injection. QA accuracy and caption-based Coverage\,/\,Precision (\%).}}
\label{tab:matched_interface}
{
\resizebox{0.99\textwidth}{!}{
\begin{tabular}{l cc cc cc c c}
\toprule
\multirow{2.5}{*}{Injection interface} & \multicolumn{2}{c}{QA accuracy} & \multicolumn{2}{c}{Caption \lrimg} & \multicolumn{2}{c}{Caption \lrvid} & \multirow{2.5}{*}{Trainable} & \multirow{2.5}{*}{Train cost} \\
\cmidrule(lr){2-3} \cmidrule(lr){4-5} \cmidrule(lr){6-7}
& \lrimg & \lrvid & Cov. & Prec. & Cov. & Prec. & & \\
\midrule
Frozen backbone & 41.68 & 50.16 & 68.20 & 64.81 & 67.42 & 70.05 & -- & -- \\
MPM visual prompt + LoRA & 78.90 & 76.01 & 59.11 & 69.90 & 70.51 & 64.08 & 21.82M & 187.2 GPU$\cdot$h \\
Pose keypoints + LoRA & 70.15 & 68.42 & 61.69 & 65.50 & 72.20 & 66.51 & 21.82M & 156.7 GPU$\cdot$h \\
Part boxes + LoRA & 74.93 & 73.65 & 65.57 & 62.61 & 68.37 & 65.14 & 21.82M & 158.2 GPU$\cdot$h \\
\textbf{Latent (SLP, Ours)} & \textbf{79.48} & \textbf{78.69} & 67.14 & \textbf{79.19} & 67.76 & \textbf{82.88} & \textbf{98{,}304} & \textbf{51.4 GPU$\cdot$h} \\
\bottomrule
\end{tabular}}}
\end{table}

\revb{\noindent\textbf{Same prior, same data, trained interfaces: latent injection remains ahead (Table~\ref{tab:matched_interface}).}
To complete the attribution, we also \emph{train} the alternative interfaces: the same mesh-recovery output is derived and rendered as MPM, 24-joint keypoint, or part-box visual prompts and paired with LoRA, using the same 120K QA pairs and the same optimization schedule as SLP. With the prior, the data, and the schedule held fixed, these trained pixel-level interfaces remain below SLP on both subsets, while training 222$\times$ more parameters and spending 3.0--3.6$\times$ more GPU-hours. The difference is more significant outside the QA format: under the caption protocol of Sec.~\ref{sec:bench_eval}, all three pixel+LoRA variants fall \emph{below} the frozen backbone's video Precision, because updating backbone weights sacrifices general captioning ability, whereas SLP keeps the backbone weights untouched and preserves the model's generalization capacity.}

\subsection{Ablation of the Two Channels}
\label{sec:ablation}
In Table~\ref{tab:ablation_se_pe}, the semantic channel alone adds +24.5 points overall, so explicit part identity is the main source of the gain. \rev{It already raises Spatial Relation from 25.0 to 63.0, since the part map tells the model which way the subject faces (Sec.~\ref{sec:part_map}).} The positional channel adds +8.2 on Spatial Relation and +4.0 overall by giving background tokens a person-anchored frame.

\subsection{Robustness: Where Do the Gains Concentrate?}
\label{sec:robustness}
\rev{We further break down the caption-based results of Qwen3-VL-8B on \lrvid{} by viewpoint, person count, and body visibility (Table~\ref{tab:stratified}, Appendix~\ref{sec:app_stratified}). The gains are not limited to the easy case of a single person facing the camera: Precision improves in every group, most on frontal views (+15.6), where viewer-centric answering causes the most errors, and least on back, egocentric, and top-down views, where the baseline is already most accurate. It remains with two or more people (+9 to +10), even though the MPM does not single out the queried person, \revb{and is far larger on partially visible subjects (+14.9), where the 3D body prior fills in missing visual evidence, than on fully visible ones (+4.5)}. The remaining failures (Appendix~\ref{sec:app_failure}) mostly occur under heavy occlusion and unusual poses, where mesh recovery itself is unreliable.} \revb{We also test sensitivity to the prior itself (Appendix~\ref{sec:app_prior_sensitivity}): a manual inspection of 200 random images finds no left/right-inverted MPM; random local perturbations of the prior cost at most 1.3 points; and wholesale left-right inversion collapses accuracy to 29.7/29.2, so SLP indeed relies on the injected prior, while its realistic error mode costs little.}

\subsection{Generalization to Open-Ended Captioning}
\label{sec:caption_results}
\begin{table}[t]
  \centering
  \caption{Caption-based evaluation on \lrvid{} (\%; \rev{protocol 3 in Sec.~\ref{sec:bench_eval}}). Image-subset results are in Appendix~\ref{sec:app_caption_img}.}
  \label{tab:caption_eval}
  \resizebox{0.72\textwidth}{!}{
  \begin{tabular}{l cc cc cc cc cc}
    \toprule
    \multirow{2.5}{*}{Model} & \multicolumn{2}{c}{Overall} & \multicolumn{2}{c}{Appear.} & \multicolumn{2}{c}{A\,\&\,P} & \multicolumn{2}{c}{Spatial} & \multicolumn{2}{c}{Temporal} \\
    \cmidrule(lr){2-3} \cmidrule(lr){4-5} \cmidrule(lr){6-7} \cmidrule(lr){8-9} \cmidrule(lr){10-11}
    & Cov. & Prec. & Cov. & Prec. & Cov. & Prec. & Cov. & Prec. & Cov. & Prec. \\
    \midrule
    Qwen3-VL-8B & 67.42 & 70.05 & 30.89 & 65.89 & \textbf{82.47} & 71.76 & \textbf{79.40} & 68.89 & 63.18 & 69.37 \\
    \quad + \textbf{SLP}    & \textbf{67.76} & \textbf{82.88} & \textbf{35.23} & \textbf{89.15} & 80.44 & \textbf{88.22} & 77.70 & \textbf{75.16} & \textbf{66.11} & \textbf{76.58} \\
    InternVL3.5-8B     & 62.27 & 69.02 & 33.37 & 68.42 & 75.73 & 70.41 & 72.20 & 64.96 & 55.44 & 71.32 \\
    \quad + \textbf{SLP}    & \textbf{68.27} & \textbf{84.86} & \textbf{41.01} & \textbf{88.92} & \textbf{81.21} & \textbf{88.66} & \textbf{73.40} & \textbf{78.47} & \textbf{65.79} & \textbf{80.76} \\
    GLM-4.1V-9B     &  54.81 & 65.69 & 40.39 & 62.66 & 65.15 & 68.46 & 63.20 & 58.07 & 40.90 & 72.63 \\
    \quad + \textbf{SLP} & \textbf{63.95} & \textbf{81.00} & \textbf{44.32} & \textbf{87.41} & \textbf{75.07} & \textbf{84.82} & \textbf{64.00} & \textbf{70.94} & \textbf{62.55} & \textbf{78.43} \\
    \bottomrule
  \end{tabular}
  }
\end{table}
Although SLP is trained only on forced-choice QA, Table~\ref{tab:caption_eval} shows that the effect transfers to free-form captions: \rev{Precision increases by 13--16 points overall, 21--25 on Appearance, and 16--18 on Action\,\&\,Pose, while Coverage stays the same or slightly increases. SLP thus does not make the model mention left and right more often, but makes the mentioned sides correct.}

\noindent\textbf{Efficiency.}\label{sec:efficiency} \rev{The extra inference cost, including the mesh model, is small (Appendix~\ref{sec:app_efficiency}). With Qwen3-VL-8B, MPM extraction takes 0.30\,s per image and 0.57\,s per 16-frame clip, compared with 2.8\,s for MLLM inference, and it is computed only once per input. SLP itself adds only 0.01--0.02\,s.} Qualitative examples and failure cases are in Appendix~\ref{sec:app_more_results}.

\section{Conclusion}
We studied human subject-centered LR discrimination in MLLMs. \lrbench{}, a human-labeled image-and-video benchmark with a mirror-paired protocol, \rev{shows that current models are not only inaccurate but largely mirror-invariant, answering from priors and the viewer's frame rather than the subject's.} Spatial Latent Prompt injects a Mesh-Derived Part Map into frozen visual tokens with fewer than 0.1M parameters and raises three backbones from near chance to 77--80\% \rev{while substantially restoring mirror-sensitivity, which neither full fine-tuning nor visual prompting with the same labels achieves. Remaining errors occur mostly where mesh recovery fails and should shrink with better mesh models.}

\bibliography{references}
\bibliographystyle{authoryear}

\clearpage
\appendix
\section{Benchmark and Evaluation Details}
\label{sec:app_eval_details}

\subsection{Training and Benchmark Data Separation}
\label{sec:app_data_separation}
To rule out any data leakage between training and evaluation, \lrbench{} and the training data of SLP are kept disjoint at the \emph{source} level, rather than merely at the level of question text. The underlying images and videos are drawn from separate source pools, so that no source item, and therefore no mother video, temporally adjacent clip, or repeated subject, is shared between the two splits. Because the separation is enforced on the raw visual sources before any question generation, near-duplicate risks such as different clips of the same mother video or neighboring frames of the same shot cannot cross the training/evaluation boundary. Strong performance on \lrbench{} therefore cannot be attributed to memorizing benchmark-adjacent visual content.

\subsection{Input Preprocessing}
For all evaluations, images and video frames are resized so that the longer side is 512 pixels while preserving the aspect ratio. For videos we uniformly sample 16 frames. The same preprocessing is used for binary QA, mirror-consistency, and caption-based evaluation. For the mirrored version of an item, every frame is flipped horizontally and the ground-truth answer is swapped; the question text is unchanged.

\subsection{Evaluation Prompts}
\paragraph{LR binary QA prompt.}
We append a concise output instruction after each question:
\begin{lstlisting}
[Question] Output your option directly.
\end{lstlisting}
This discourages long chain-of-thought outputs and makes parsing reliable. The script then extracts the predicted option and compares it with the ground truth.

\paragraph{Caption generation prompt.}
\begin{lstlisting}
Give a detailed description of the people in this video, covering their appearance, actions & pose, and spatial relationships with egocentric left-right details.
For appearance, describe clothing, accessories, and distinctive features, with left-right details -- for example, which ear has an earring, or which arm has a tattoo/pattern.
For actions and poses, specify which side of body part is involved -- such as which hand, arm, leg, or foot performs each action, and which direction each person turns, faces.
For spatial relationships, describe where objects or other people are positioned relative to each person -- specifically whether they are to the person's left or right.
Be explicit about left and right throughout.
\end{lstlisting}
In this prompt, ``egocentric left-right'' denotes each depicted person's own left and right, i.e., the subject-centered FoR of Sec.~\ref{sec:benchmark}; annotators and the judge use this convention throughout.

\paragraph{Caption judge prompt.}
The judge (Qwen3-235B-A22B, text-only) receives the caption, the question, and the ground-truth answer, and outputs one of \textit{Correct}, \textit{Incorrect}, or \textit{Not Mentioned}. System prompt:
\begin{lstlisting}
You are a strict and precise evaluator for video caption quality assessment.
Your task is to determine whether a generated caption contains the correct left/right spatial information to answer a given question about a video.
Always output valid JSON only, with no markdown, no extra text.
\end{lstlisting}
User prompt template:
\begin{lstlisting}
You are given:
- [Generated Caption]: A caption describing a video, generated by a vision-language model.
- [Question]: A specific question about left/right spatial relationships in the video.
- [Ground Truth Answer]: The correct answer to the question.

Your task is to classify how well the [Generated Caption] covers the information needed to answer the [Question].

## Classification Categories
Choose exactly ONE of the following:
- "Correct": The caption contains information that correctly reflects or indirectly reasons the ground truth answer to the question, even if phrased differently.
- "Incorrect": The caption mentions the relevant subject but gives the wrong left/right direction, contradicting the ground truth.
- "Not Mentioned": The caption does not mention the subject of the question at all, making it impossible to answer from the caption.

## Input
[Generated Caption]: {caption}
[Question]: {question}
[Ground Truth Answer]: {answer}

## Output Format
Output a JSON object with exactly two keys:
- "reasoning": A brief step-by-step analysis (2-3 sentences) comparing the caption against the question and ground truth, focusing on left/right correctness.
- "category": One of exactly: "Correct", "Incorrect", "Not Mentioned"

Output the JSON object only. No markdown fences, no extra text.
\end{lstlisting}
Coverage and Precision are computed from the label counts as defined in Sec.~\ref{sec:bench_eval}.

\section{Method Details}
\label{sec:app_method_details}

\subsection{Background Relative Position Encoding}
\label{sec:app_bg_pos_encoding}
Given the MPM, we merge all non-background categories into a foreground mask and compute its normalized centroid $(\bar r,\bar c)$ on the visual-token grid. For a background token at normalized coordinate $(r_i,c_i)$ the relative coordinate is $\boldsymbol{\rho}_i = (\Delta r_i, \Delta c_i) = (r_i-\bar r,\, c_i-\bar c)$. Each scalar $x \in \{\Delta r_i,\Delta c_i\}$ is encoded with $L$ frequency bands,
\begin{equation}
    \gamma(x) = [\sin(2^0\pi x), \ldots, \sin(2^{L-1}\pi x),\; \cos(2^0\pi x), \ldots, \cos(2^{L-1}\pi x)],
\end{equation}
and the two axes are concatenated, $\gamma(\boldsymbol{\rho}_i) = [\gamma(\Delta r_i), \gamma(\Delta c_i)] \in \mathbb{R}^{4L}$, with $L=4$. A learnable linear layer maps this to the token dimension, $\boldsymbol{\delta}^{\mathrm{pos}}_i = \mathbf{W}_{\mathrm{pos}}\gamma(\boldsymbol{\rho}_i) + \mathbf{b}_{\mathrm{pos}}$, with $\mathbf{W}_{\mathrm{pos}}$ and $\mathbf{b}_{\mathrm{pos}}$ zero-initialized so that the visual representation is unchanged at the start of training.

\paragraph{Multi-person scenes.}
The centroid provides a scene-level human-centric anchor, which the MLLM combines with the per-token part embeddings, the visual content, and the question to resolve the queried person; empirically this suffices to improve the Spatial-Relation subset substantially (Sec.~\ref{sec:ablation}).

\subsection{Video MPM Pipeline}
\label{sec:app_video_mpm}
Deriving the MPM for videos builds directly on off-the-shelf mesh recovery~\citep{gao2025sambody4d,yang2026sam3dbody,yang2026fast}. Because SLP only needs the anatomical left and right regions \emph{within each frame}, it requires neither cross-frame identity tracking nor mask propagation.

\paragraph{Per-frame mesh recovery and part projection.} SAM3D-Body~\citep{yang2026sam3dbody}, accelerated with Fast SAM3D-Body~\citep{yang2026fast}, is run independently on each frame. For every detected person the mesh is projected onto the image plane and converted into the six-category part map plus background, exactly as for images.

\paragraph{Frame alignment.} The MLLM consumes 16 uniformly sampled frames per clip, and the MPM is built only for these 16 frames, so the injected prior is exactly aligned with the model input and no dense processing of the full video is needed.

\paragraph{Multi-person handling.} When several people are present, their part maps are composited into one frame-level MPM in order of decreasing mask area, so larger (typically closer) subjects are drawn first and smaller ones overlaid on top. No ``target'' person is selected. The merged MPM describes the human-structural layout of the whole scene, and the MLLM resolves the queried subject from the question and visual context, exactly as the baseline must.

\subsection{Fine-Tuning Baselines}
\label{sec:app_ft}
\rev{The full-parameter SFT and LoRA baselines in Table~\ref{tab:sft_lora} are trained on exactly the same 120K LR QA pairs as SLP, for the same number of optimization steps and with the same batch size of 192, but without the MPM. Both use AdamW with a cosine decay schedule and linear warm-up, and the LoRA adapters are attached to all attention and MLP projections of the LLM. Evaluation follows the protocol of Sec.~\ref{sec:setup}.}

\revb{Table~\ref{tab:app_hyperparams} reports the complete optimization settings of SLP and the trained-interface baselines of Table~\ref{tab:matched_interface}. All runs share batch size 192, AdamW ($\beta{=}(0.9,0.999)$, $\epsilon{=}10^{-8}$), weight decay 0, gradient clipping 1.0, cosine decay with a 0.05 warmup ratio, inputs resized to a long side of 512, and 2 epochs (1,366 steps). Every LoRA run (including the LoRA baseline of Table~\ref{tab:sft_lora}) uses rank 8 with learning rate $10^{-4}$, attached to the q/k/v/o and gate/up/down projections of all LLM layers (21,823,488 trainable parameters); the full-parameter SFT baseline of Table~\ref{tab:sft_lora} uses $2\times10^{-5}$. The visual-prompt baselines of Table~\ref{tab:visual_prompt} are, in contrast, training-free: the prior is supplied purely through pixels to the fully frozen backbone, with no trainable component. The comparisons are insensitive to the LoRA configuration: for the strongest trained interface (MPM visual prompt + LoRA), varying the learning rate over $\{5\times10^{-5}, 10^{-4}, 2\times10^{-4}\}$ and the rank over $\{8, 16\}$ keeps \lrimg{} accuracy within 77.48--78.98; no setting exceeds SLP, which reaches 79.48 with 222$\times$ fewer trainable parameters and about a third of the GPU-hours, and the comparison of injection interfaces in Table~\ref{tab:matched_interface} rests on the caption-level results as much as on QA accuracy.}

\begin{table}[!htbp]
  \centering
  \caption{\revb{Optimization settings of SLP and the trained-interface baselines (Table~\ref{tab:matched_interface}).}}
  \label{tab:app_hyperparams}
  {
  \resizebox{0.92\textwidth}{!}{
  \begin{tabular}{l c c c c}
    \toprule
    Method & Trainable params & Initial LR & LoRA rank & GPU-hours \\
    \midrule
    SLP (part embeddings + positional projection) & 98,304 & $10^{-2}$ & -- & 51.4 \\
    MPM visual prompt + LoRA & 21,823,488 & $10^{-4}$ & 8 & 187.2 \\
    Pose keypoints + LoRA & 21,823,488 & $10^{-4}$ & 8 & 156.7 \\
    Part boxes + LoRA & 21,823,488 & $10^{-4}$ & 8 & 158.2 \\
    \bottomrule
  \end{tabular}}}
\end{table}
\FloatBarrier

\subsection{Robustness of the Mesh-Derived Part Map}
\label{sec:app_mpm_robustness}
\begin{figure}[!htbp]
    \centering
    \includegraphics[width=0.85\linewidth]{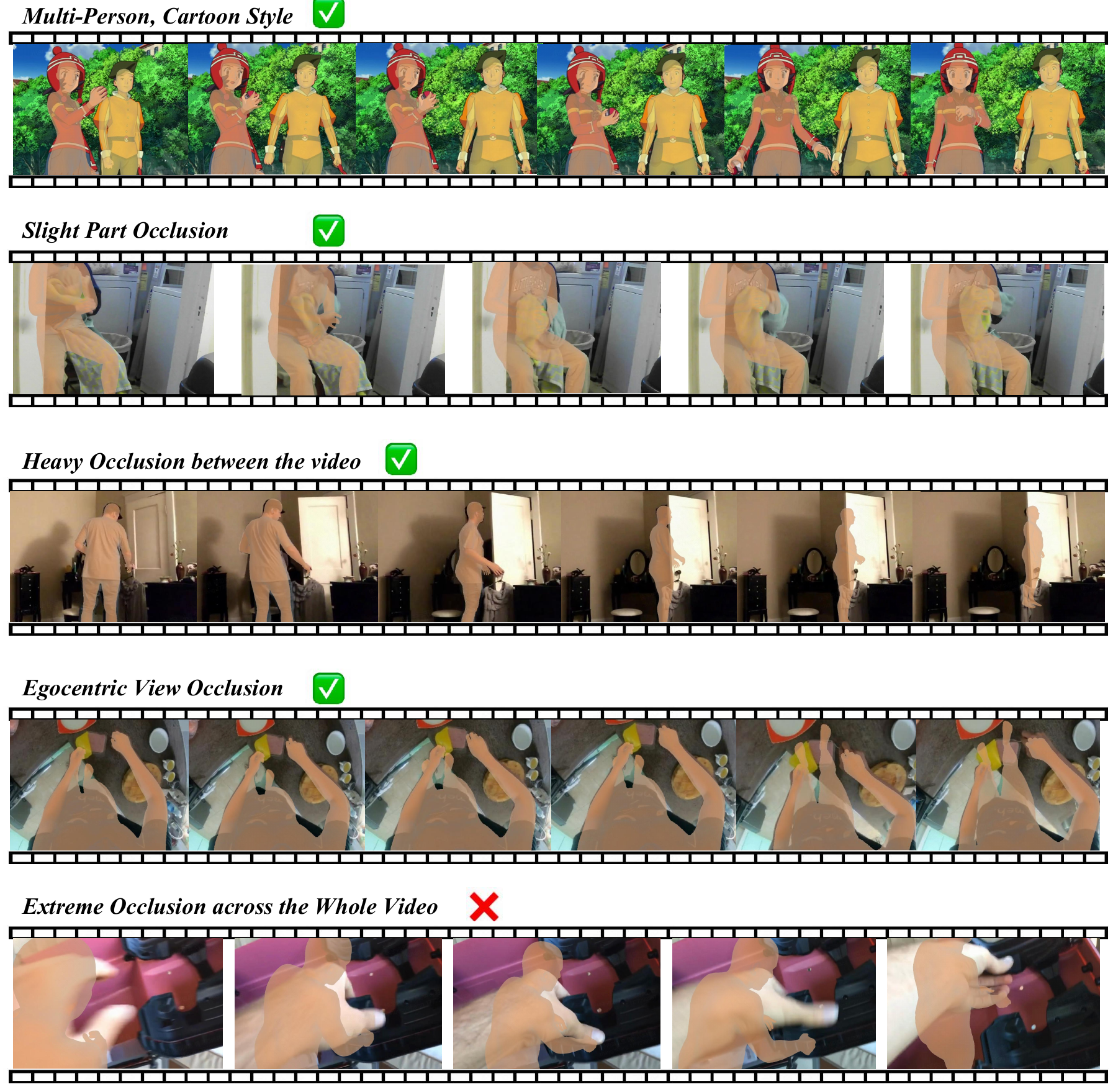}
    \caption{Examples of Mesh-Derived Part Maps from SAM3D-Body. Reconstructions are reliable in common scenarios; failures arise mainly under extreme occlusion, truncation, or minimal visible body area.}
    \label{fig:app_mpm_robustness}
\end{figure}

Figure~\ref{fig:app_mpm_robustness} shows MPMs produced by SAM3D-Body across common and moderately challenging scenes, where the meshes provide reliable part-level left/right cues in the large majority of cases. Failures concentrate under extreme visibility degradation: heavy occlusion, severe truncation, or egocentric views where only a single hand is visible. SLP is tolerant to small local errors because patch-level pooling aggregates evidence over a token's receptive field and lateral sharpening (Eq.~\ref{eq:sharpen}) emphasizes confident lateral regions, so a globally correct layout with pixel-level noise yields an essentially unchanged prompt.

\FloatBarrier

\subsection{Efficiency and Latency}
\label{sec:app_efficiency}
Table~\ref{tab:latency} reports the end-to-end cost discussed in Sec.~\ref{sec:efficiency}. MPM extraction is off the interactive path: it is computed once per image or clip and reused across all questions about that input, and because laterality is defined per frame the 16 frames are processed independently and can be batched. SLP adds a negligible overhead to MLLM inference since it adds a prompt to existing visual tokens without changing the token count. The MPM cost can be reduced further with faster mesh estimators or bypassed when body pose is available from depth sensors.

\begin{table}[!htbp]
  \centering
  \caption{End-to-end latency on a single GPU with Qwen3-VL-8B. MLLM inference uses a fixed budget of 64 generated tokens.}
  \label{tab:latency}
  \resizebox{0.75\textwidth}{!}{
  \begin{tabular}{l cc cc}
    \toprule
    & \multicolumn{2}{c}{Single image} & \multicolumn{2}{c}{16-frame video} \\
    \cmidrule(lr){2-3} \cmidrule(lr){4-5}
    Stage & Baseline & + SLP & Baseline & + SLP \\
    \midrule
    MPM extraction (det.\ + mesh + render; once per input) & -- & 0.30\,s & -- & 0.57\,s \\
    MLLM inference (prefill + decode) & 2.75\,s & 2.76\,s & 2.81\,s & 2.83\,s \\
    \bottomrule
  \end{tabular}}
\end{table}
\FloatBarrier

\section{Additional Experimental Results}
\label{sec:app_more_results}

\subsection{Stratified Caption Results}
\label{sec:app_stratified}
\rev{Table~\ref{tab:stratified} breaks down the caption-based results of Qwen3-VL-8B on \lrvid{}, with and without SLP, by the source attributes annotated in \lrbench{} (Sec.~\ref{sec:bench_stats}). Precision improves in every group. The gain is largest on frontal views (+15.6), where the viewer's frame is the mirror image of the subject's frame and viewer-centric answering causes the most errors. It is smallest on the remaining viewpoints (\revb{+2.2}; back, egocentric, top-down, and changing viewpoints), where the baseline is already the most accurate, likely because for back views the two frames coincide. The gain remains with two people (+9.3) and with three or more people (\revb{+10.1}), even though the MPM does not single out the queried person, and \revb{is far larger on partially visible subjects (+14.9), where the 3D body prior helps fill in missing visual evidence, than on fully visible ones (+4.5)}. Coverage, which SLP does not target, stays almost the same.}

\begin{table}[!htbp]
  \centering
  \caption{\rev{Caption-based evaluation of Qwen3-VL-8B on \lrvid{} (Coverage / Precision, \%) stratified by camera viewpoint, person count, and body visibility.}}
  \label{tab:stratified}
  \resizebox{0.99\textwidth}{!}{
  \begin{tabular}{l ccc ccc cc}
    \toprule
    & \multicolumn{3}{c}{Camera viewpoint} & \multicolumn{3}{c}{Person count} & \multicolumn{2}{c}{Body visibility} \\
    \cmidrule(lr){2-4} \cmidrule(lr){5-7} \cmidrule(lr){8-9}
    & Front & Side & Other & 1 & 2 & $\geq$3 & Full & Partial \\
    \midrule
    \revb{Qwen3-VL-8B} & \revb{67.29 / 68.64} & \revb{67.93 / 69.46} & \revb{66.05 / 79.26} & \revb{66.90 / 69.79} & \revb{69.73 / 70.69} & \revb{61.90 / 68.91} & \revb{62.00 / 73.28} & \revb{68.89 / 69.27} \\
    \revb{\quad + \textbf{SLP}} & \revb{67.85 / \textbf{84.23}} & \revb{67.78 / \textbf{81.63}} & \revb{67.28 / \textbf{81.46}} & \revb{68.71 / \textbf{85.65}} & \revb{68.49 / \textbf{79.97}} & \revb{60.52 / \textbf{79.02}} & \revb{65.97 / \textbf{77.74}} & \revb{68.24 / \textbf{84.21}} \\
    \bottomrule
  \end{tabular}}
\end{table}

\subsection{Caption-Based Evaluation on \lrimg}
\label{sec:app_caption_img}
Table~\ref{tab:app_caption_eval_img} complements the video caption results in Sec.~\ref{sec:caption_results}. SLP improves caption Precision by 14.4, 19.2, and 24.3 points overall on Qwen3-VL-8B, InternVL3.5-8B, and GLM-4.1V-9B respectively, while Coverage fluctuates within a few points: open-ended captioning depends on whether the model chooses to mention an LR detail at all, which SLP does not target, whereas the correctness of the mentioned details, which SLP does target, improves consistently. GLM-4.1V-9B's low absolute Coverage reflects a weaker base captioning tendency toward LR detail.

\begin{table}[!htbp]
  \centering
  \caption{Caption-based evaluation on \lrimg{} (\%). Coverage and Precision as defined in Sec.~\ref{sec:bench_eval}.}
  \label{tab:app_caption_eval_img}
  \resizebox{0.8\textwidth}{!}{
  \begin{tabular}{l cc cc cc cc}
    \toprule
    \multirow{2.5}{*}{Model} & \multicolumn{2}{c}{Overall} & \multicolumn{2}{c}{Appear.} & \multicolumn{2}{c}{A\,\&\,P} & \multicolumn{2}{c}{Spatial}\\
    \cmidrule(lr){2-3} \cmidrule(lr){4-5} \cmidrule(lr){6-7} \cmidrule(lr){8-9}
    & Cov. & Prec. & Cov. & Prec. & Cov. & Prec. & Cov. & Prec. \\
    \midrule
    Qwen3-VL-8B  & 68.20 & 64.81 & 60.00 & 61.94 & 66.34 & 65.20 & 82.00 & 67.74 \\
    \quad + \textbf{SLP} & 67.14 & \textbf{79.19} & 56.40 & \textbf{82.51} & 68.21 & \textbf{73.76} & 82.40 & \textbf{79.37} \\
    InternVL3.5-8B      & 66.38 & 63.01  & 58.87 & 65.35 & 62.45 & 64.93 & 80.80 & 59.28 \\
    \quad + \textbf{SLP} & 68.81 & \textbf{82.16} & 63.87 & \textbf{84.86} & 71.46 & \textbf{82.49} & 74.10 & \textbf{78.41}  \\
    GLM-4.1V-9B   & 47.69 & 56.00 & 45.31 & 60.73 & 41.81 & 60.45 & 55.80 & 48.51 \\
    \quad + \textbf{SLP} & 47.35 & \textbf{80.28} & 47.13 & \textbf{84.58} & 50.94 & \textbf{80.84} & 44.80 & \textbf{72.99} \\
    \bottomrule
  \end{tabular}
  }
\end{table}

\begin{figure}[!htbp]
    \centering
    \includegraphics[width=0.99\linewidth]{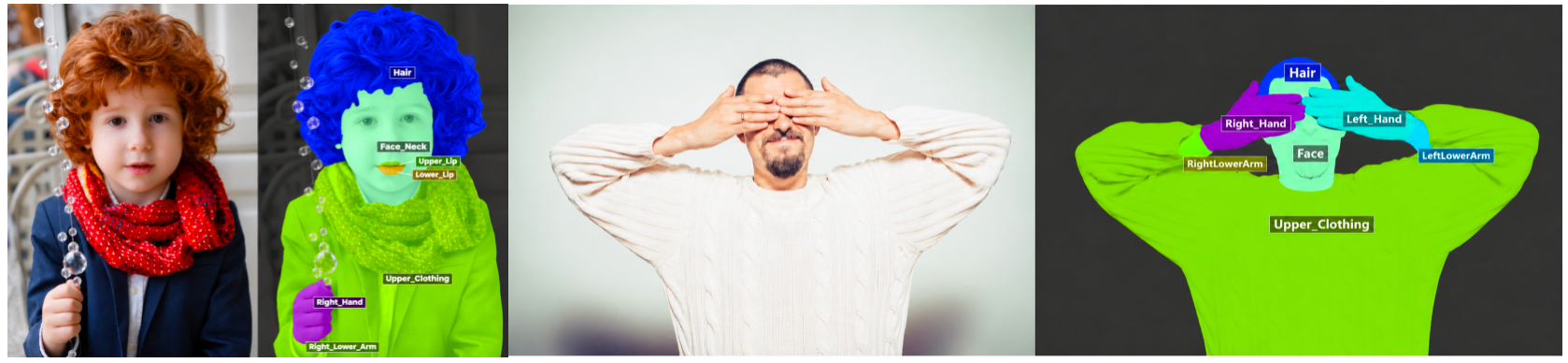}
    \caption{\revb{Sapiens parsing outputs on clothed subjects (input left, parsing right). Covered limbs are labeled \emph{Upper\_Clothing}; only the exposed hands and forearms receive left/right limb labels (e.g., \emph{Right\_Hand}, \emph{Left\_Lower\_Arm}).}}
    \label{fig:app_sapiens_seg}
\end{figure}

\revb{
\subsection{Matched-Representation Comparison with Parsing Maps}
\label{sec:app_matched_repr}
To isolate the choice of structural prior from the injection interface, we keep the SLP architecture and training recipe fixed and only replace the MPM with a Sapiens~\citep{khirodkar2024sapiens} human parsing map: the parsing-based prior reaches 73.72 on \lrimg{}, against 79.48 for the MPM. Two factors explain the gap. First, in the parsing label taxonomy, clothing categories take precedence over limb categories, so limbs covered by clothing (or outside the frame) carry no left/right labels at all, whereas the mesh-derived MPM assigns left/right part labels from 3D body geometry, independently of what covers the body. Automatically annotating every \lrimg{} QA pair for limb visibility (DeepSeek-Flash v4.1; Table~\ref{tab:app_limb_visibility}) shows that the lateralized limbs are at least partly covered in 52.1\% of QA pairs, and the accuracy gap between the two priors concentrates on exactly this group ($-8.3$ points, vs.\ $-3.0$ where both limb pairs are visible). Second, the parsing quality itself degrades on loose clothing, a known limitation that the Sapiens authors attribute to training on fitted-clothing data, which lowers the reliability of the prior even where limbs are visible. Figure~\ref{fig:app_sapiens_seg} shows two qualitative examples of the parsing output: limb regions covered by clothing carry clothing labels rather than left/right limb labels, and only the exposed hands and forearms receive lateral labels.
}

\begin{table}[!htbp]
  \centering
  \caption{\revb{Limb visibility on \lrimg{} (3,299 QA pairs) and accuracy (\%) of the two priors under the same SLP interface.}}
  \label{tab:app_limb_visibility}
  {
  \resizebox{0.78\textwidth}{!}{
  \begin{tabular}{l c c c c}
    \toprule
    Limb visibility & \# QA & Share & Sapiens parsing & MPM (Ours) \\
    \midrule
    Both forearms and lower legs mostly visible & 1,579 & 47.86\% & 77.07 & \textbf{80.05} \\
    Limbs partly or fully covered (clothing / out of frame) & 1,720 & 52.14\% & 70.64 & \textbf{78.95} \\
    \bottomrule
  \end{tabular}}}
\end{table}
\FloatBarrier

{
\subsection{Sensitivity to the Mesh Prior}
\label{sec:app_prior_sensitivity}
We quantify how SLP behaves when the injected prior is wrong, separating the error mode that occurs in practice from an adversarial worst case.

\noindent\textbf{Left/right inversions are empirically absent.} We manually inspected 200 randomly sampled images and found no case in which the MPM's anatomical left/right was inverted (0/200; by the rule of three, this bounds the inversion rate below ${\sim}1.5\%$ at 95\% confidence). We also re-examined the remaining failure cases of SLP (Appendix~\ref{sec:app_failure}): none is attributable to a left/right-inverted MPM. What mesh recovery exhibits in practice is instead \emph{spatial imprecision}: under heavy occlusion and unusual poses the part map remains correctly sided but can be locally misplaced. Because inversions are so rare, an explicit confidence gate would bring little benefit: the detection-stage confidence threshold already filters unreliable subjects, so SLP uses no additional gate.

\noindent\textbf{Robustness to realistic imprecision.} We simulate this mode by swapping each visual patch's prior with that of a random patch within a radius of 1 / 2 / 3 / 5 patches (perturbation levels 1--4; patch size 16, input long side 512), averaged over repeated runs (Table~\ref{tab:app_perturbation}). Degradation is at most 1.3 points on images and 1.0 point on videos, leaving SLP more than 27 points above the frozen backbone throughout.

\noindent\textbf{Adversarial stress test.} Deliberately swapping left and right throughout the MPM collapses accuracy from 79.48 to 29.71 on images and from 78.69 to 29.16 on videos, below the frozen backbone (41.68 / 50.16). SLP thus indeed relies on the injected prior rather than ignoring it. This bounds the worst case, and the inspection above shows this regime does not arise in practice.
}

\begin{table}[!htbp]
  \centering
  \caption{\revb{Accuracy (\%) of SLP (Qwen3-VL-8B) under local perturbation of the prior. Level 0 is the unperturbed model; levels 1--4 swap each patch's prior within a radius of 1 / 2 / 3 / 5 patches.}}
  \label{tab:app_perturbation}
  {
  \resizebox{0.99\textwidth}{!}{
  \begin{tabular}{l cccc ccccc}
    \toprule
    & \multicolumn{4}{c}{\lrimg} & \multicolumn{5}{c}{\lrvid} \\
    \cmidrule(lr){2-5} \cmidrule(lr){6-10}
    Level & Overall & Appear. & A\,\&\,P & Spatial & Overall & Appear. & A\,\&\,P & Spatial & Temporal \\
    \midrule
    0 (clean) & 79.48 & 81.47 & 84.36 & 72.60 & 78.69 & 84.09 & 86.74 & 71.20 & 65.69 \\
    1 & 78.81{\scriptsize$\pm$0.18} & 81.02{\scriptsize$\pm$0.32} & 81.73{\scriptsize$\pm$0.33} & 73.17{\scriptsize$\pm$0.96} & 78.24{\scriptsize$\pm$0.12} & 83.64{\scriptsize$\pm$0.57} & 86.21{\scriptsize$\pm$0.75} & 71.03{\scriptsize$\pm$0.25} & 65.10{\scriptsize$\pm$0.24} \\
    2 & 78.78{\scriptsize$\pm$0.61} & 80.93{\scriptsize$\pm$0.81} & 81.98{\scriptsize$\pm$0.88} & 73.00{\scriptsize$\pm$0.70} & 78.04{\scriptsize$\pm$0.29} & 83.51{\scriptsize$\pm$0.78} & 86.01{\scriptsize$\pm$0.68} & 71.10{\scriptsize$\pm$0.87} & 64.57{\scriptsize$\pm$0.70} \\
    3 & 78.39{\scriptsize$\pm$0.37} & 81.13{\scriptsize$\pm$0.29} & 80.89{\scriptsize$\pm$0.14} & 72.27{\scriptsize$\pm$0.84} & 78.10{\scriptsize$\pm$0.34} & 83.88{\scriptsize$\pm$0.72} & 86.06{\scriptsize$\pm$0.38} & 71.20{\scriptsize$\pm$0.87} & 64.26{\scriptsize$\pm$1.13} \\
    4 & 78.25{\scriptsize$\pm$0.23} & 80.60{\scriptsize$\pm$0.24} & 81.23{\scriptsize$\pm$0.38} & 72.33{\scriptsize$\pm$0.45} & 77.76{\scriptsize$\pm$0.64} & 83.23{\scriptsize$\pm$0.57} & 85.48{\scriptsize$\pm$0.72} & 71.33{\scriptsize$\pm$0.64} & 64.19{\scriptsize$\pm$0.97} \\
    \bottomrule
  \end{tabular}}}
\end{table}
\FloatBarrier

\revb{
\subsection{External Validation on MirrorQA}
\label{sec:app_mirrorqa}
We evaluate SLP on the human subset of the concurrent MirrorQA~\citep{liu-etal-2026-mirrorqa} benchmark (725 questions; 363 left / 362 right), without any tuning on its data (Table~\ref{tab:app_mirrorqa}). The MirrorQA baselines are LoRA-finetuned on MirrorQA's own training set, yet remain strongly side-imbalanced (e.g., 74.10 left vs.\ 36.19 right), echoing the finding of Table~\ref{tab:sft_lora} that plain fine-tuning struggles to learn balanced, subject-centered laterality. SLP, trained only on our 120K LR QA pairs, lifts its frozen backbone from 44.79 to 82.48 with both sides balanced.
}

\begin{table}[!htbp]
  \centering
  \caption{\revb{Accuracy (\%) on the human subset of MirrorQA. MirrorQA reports per-side accuracy only; the overall column for its baselines is computed from the reported per-side accuracies and the official test counts.}}
  \label{tab:app_mirrorqa}
  {
  \resizebox{0.72\textwidth}{!}{
  \begin{tabular}{l c c c}
    \toprule
    Model & Human left & Human right & Human overall \\
    \midrule
    LLaVA-v1.6-7B (LoRA; \citealp{liu-etal-2026-mirrorqa}) & 60.33 & 75.14 & 67.72 \\
    Qwen2.5-VL-7B (LoRA; \citealp{liu-etal-2026-mirrorqa}) & 74.10 & 36.19 & 55.17 \\
    InternVL3-8B (LoRA; \citealp{liu-etal-2026-mirrorqa}) & 66.39 & 40.61 & 53.52 \\
    mPLUG-Owl3-7B (LoRA; \citealp{liu-etal-2026-mirrorqa}) & 66.67 & 56.91 & 61.79 \\
    Qwen3-VL-8B (frozen) & 36.88 & 52.72 & 44.79 \\
    \quad + \textbf{SLP (Ours)} & \textbf{78.51} & \textbf{86.46} & \textbf{82.48} \\
    \bottomrule
  \end{tabular}}}
\end{table}
\FloatBarrier

{
\subsection{Linear-Probe and Diagnostic-Control Details}
\label{sec:app_probe}
\noindent\textbf{Linear probe (Figure~\ref{fig:teaser}b).} The probe uses human-centric images with left/right-balanced sampling to remove label-distribution bias, split into 2,200 training and 500 test images with no overlap. Features are 4096-dimensional token features from the frozen Qwen3-VL-8B ViT, average-pooled over the left/right limb tokens identified by the MPM and paired with the corresponding laterality label. The classifier is a linear binary classifier trained with L-BFGS (step size determined by the solver, at most 1,000 iterations) on top of the frozen ViT.

\noindent\textbf{Diagnostic controls.} Two controls on the frozen Qwen3-VL-8B separate candidate explanations of the failure (Table~\ref{tab:app_controls}). Removing the visual input \emph{raises} accuracy to 56.17 / 57.19 (a modest language-side prior), while adding the image lowers it to 41.68 / 50.16: the visual input is used, and using it systematically pushes answers toward the wrong side. Appending an explicit frame-of-reference instruction (``answer in the depicted person's own frame, not the viewer's'') changes accuracy only marginally, so the subject-centered frame cannot be elicited by prompting: the bottleneck is perceptual rather than linguistic.
}

\begin{table}[!htbp]
  \centering
  \caption{\revb{Diagnostic controls on the frozen Qwen3-VL-8B backbone (accuracy, \%).}}
  \label{tab:app_controls}
  {
  \resizebox{0.55\textwidth}{!}{
  \begin{tabular}{l c c}
    \toprule
    Setting & \lrimg & \lrvid \\
    \midrule
    Standard (visual input + question) & 41.68 & 50.16 \\
    Question-only (no visual input) & 56.17 & 57.19 \\
    Explicit frame-of-reference instruction & 43.86 & 48.12 \\
    \bottomrule
  \end{tabular}}}
\end{table}
\FloatBarrier

\subsection{Qualitative Results}
\begin{figure}[!htbp]
    \centering
    \includegraphics[width=0.62\textwidth]{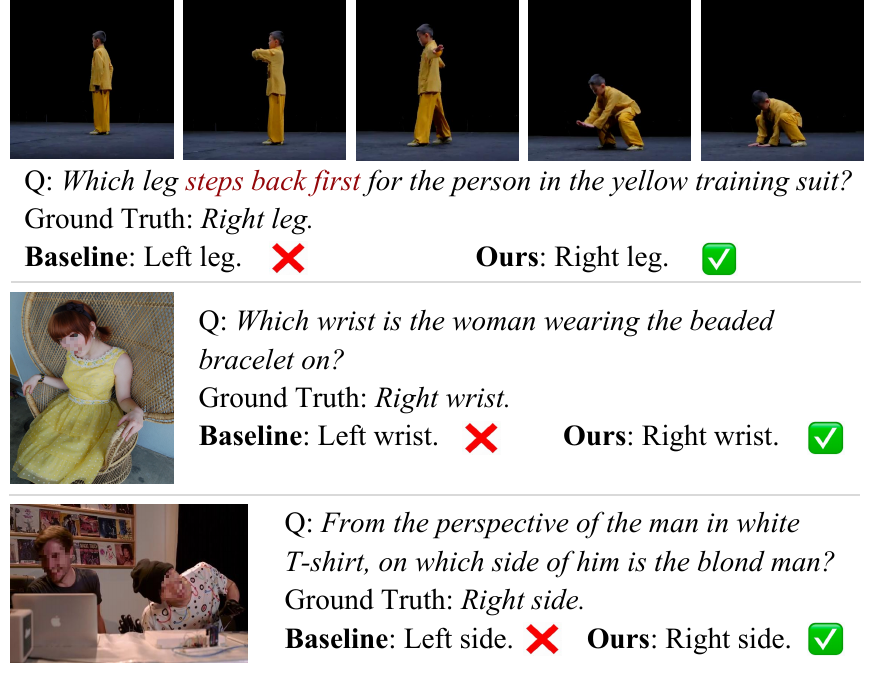}
   \caption{Qualitative results on \lrbench{}: the baseline follows the viewer's frame, whereas SLP grounds its answer in the subject's frame across appearance, action tracking, and person-relative spatial relations.}
  \label{fig:vis}
\end{figure}
\begin{figure}[!htbp]
    \centering
    \includegraphics[width=0.68\linewidth]{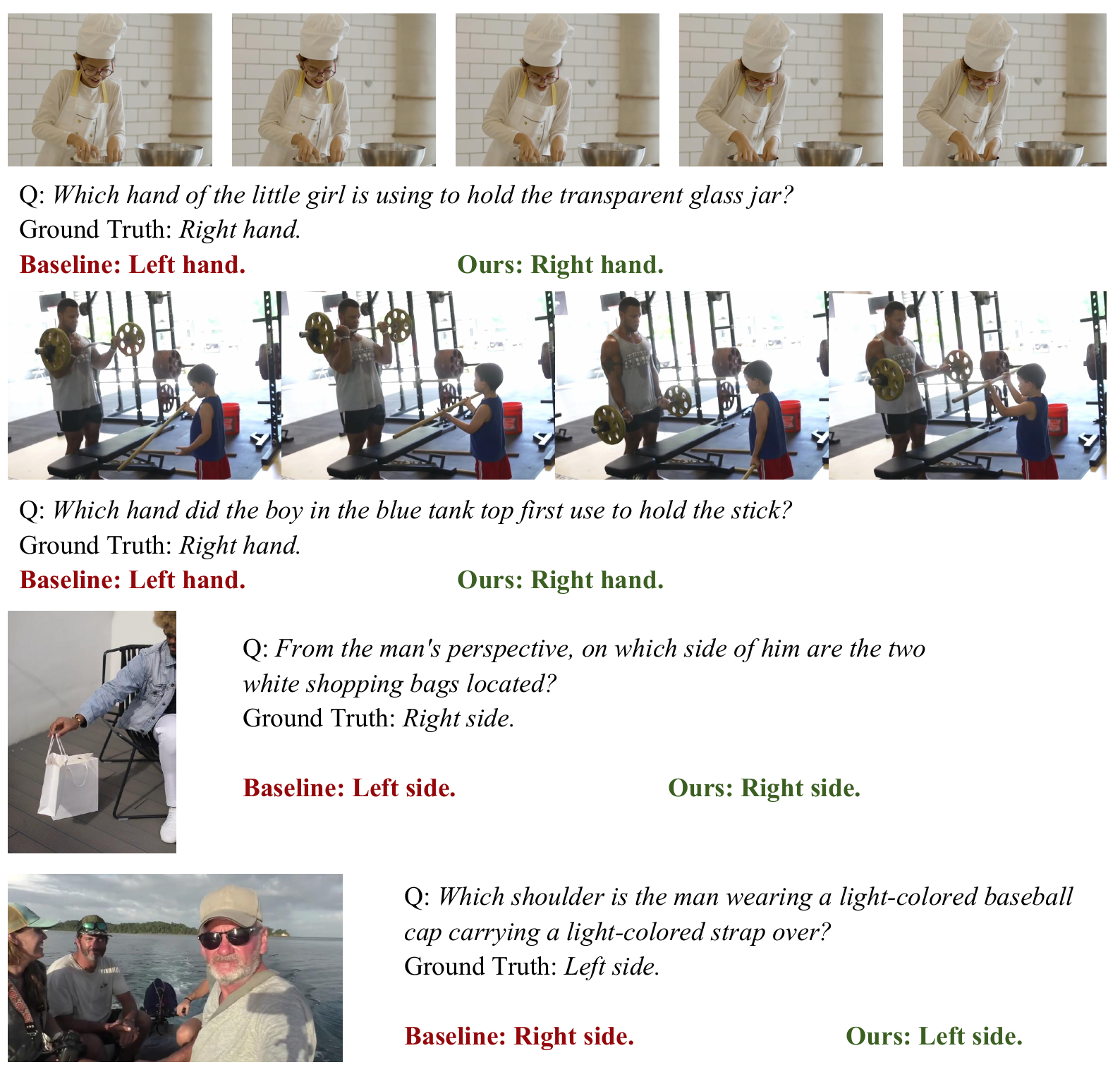}
    \caption{Additional qualitative results for LR binary QA on \lrbench.}
    \label{fig:app_vis_res}
\end{figure}
\begin{figure}[!htbp]
    \centering
    \includegraphics[width=0.88\linewidth]{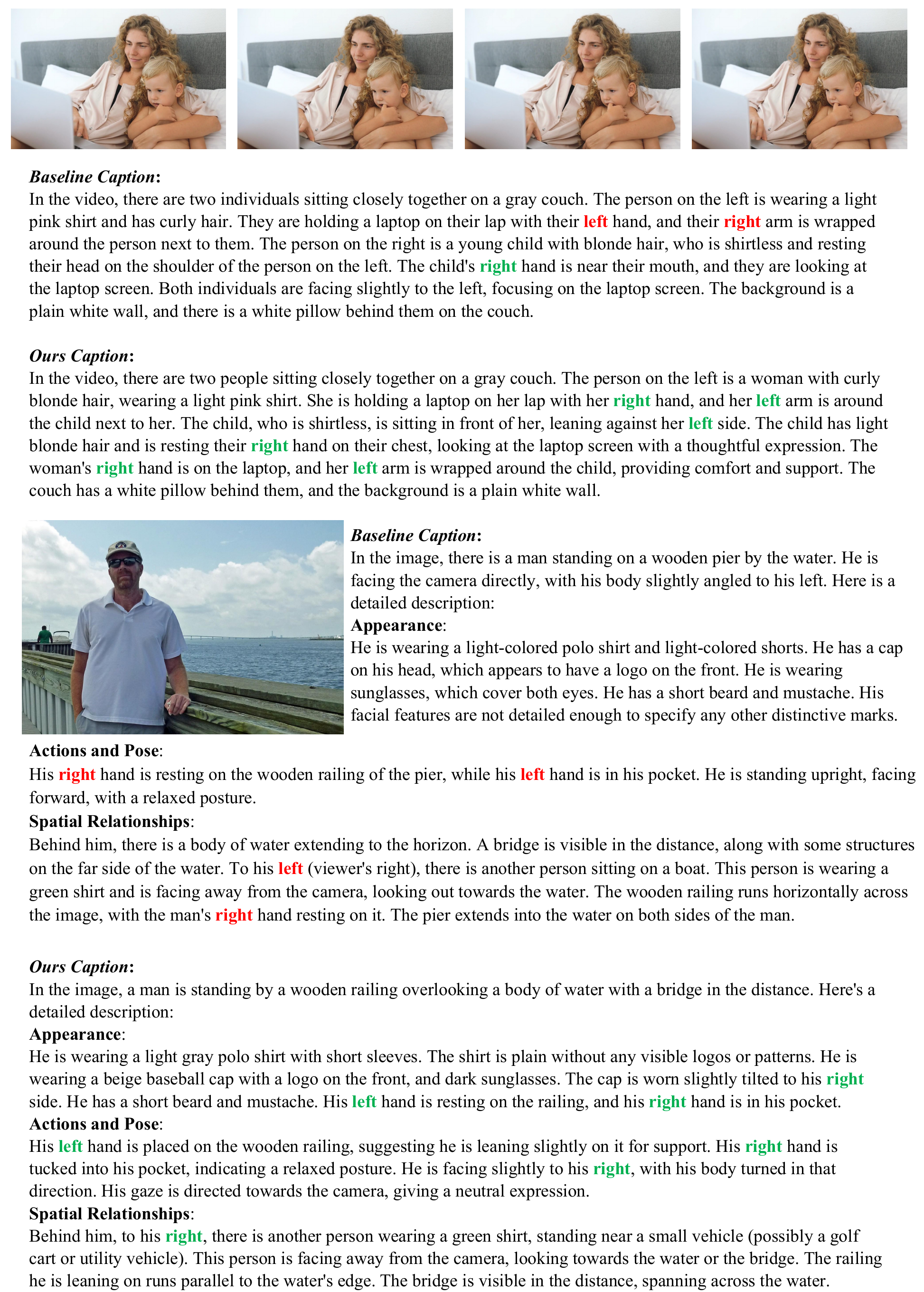}
    \caption{Qualitative examples for caption-based evaluation. Wrong LR descriptions are shown in \textcolor{red}{red} and correct ones in \textcolor{green}{green}.}
    \label{fig:app_caption_res}
\end{figure}

Figure~\ref{fig:vis} shows typical cases where the baseline answers in screen coordinates while SLP answers in the subject's frame. Figure~\ref{fig:app_vis_res} shows further QA cases across the four categories; the baseline typically follows viewer-centric cues, whereas SLP grounds its answer in the subject's frame. Figure~\ref{fig:app_caption_res} shows caption examples, where SLP corrects the side of mentioned body parts, actions, and surrounding objects while leaving the rest of the caption intact.

\subsection{Failure Cases}
\label{sec:app_failure}
\begin{figure}[!htbp]
    \centering
    \includegraphics[width=0.88\linewidth]{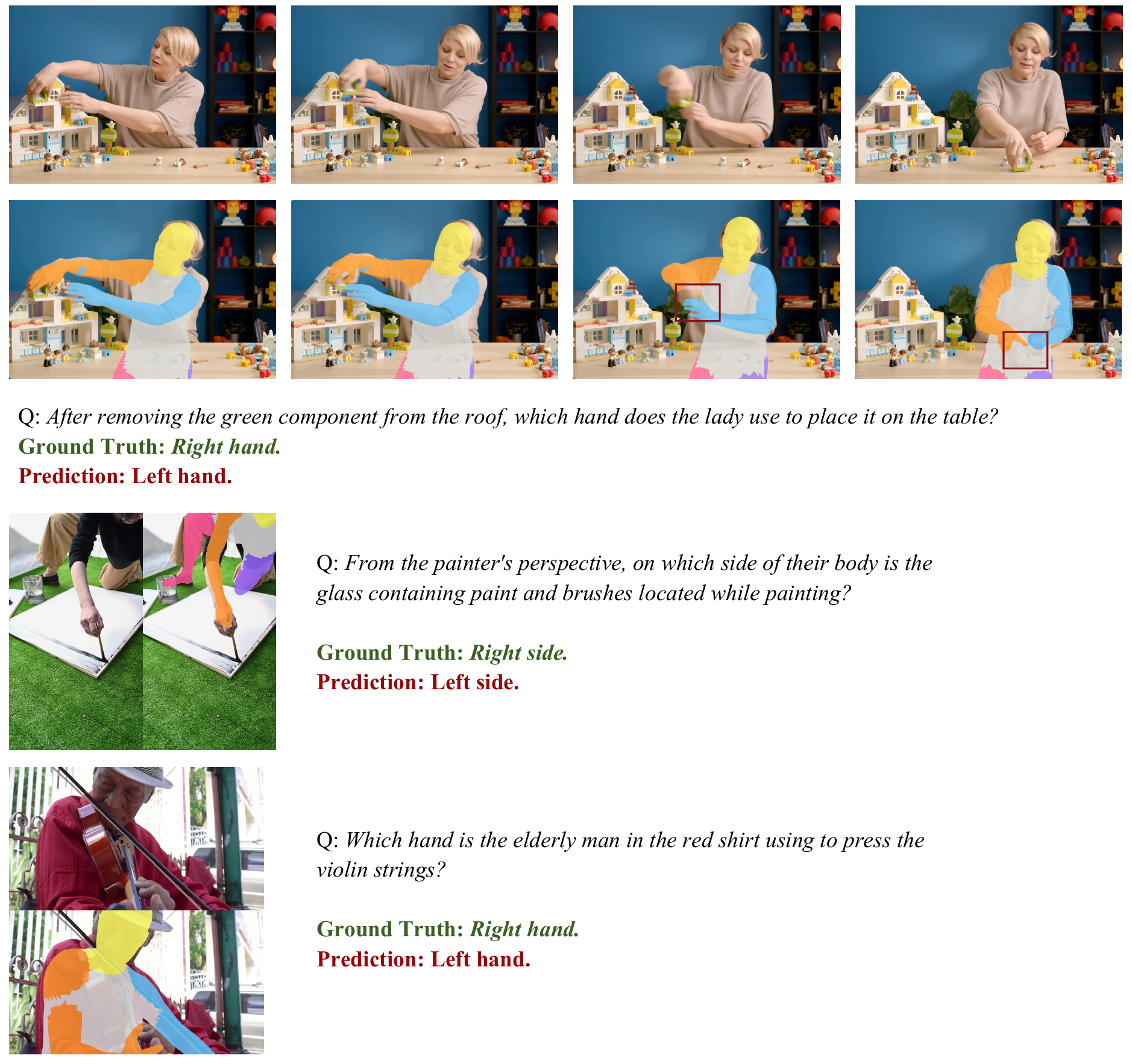}
    \caption{Failure cases for subject-centered LR understanding.}
    \label{fig:app_failure_case}
\end{figure}

Figure~\ref{fig:app_failure_case} shows representative remaining failures. In the first case both hands are close to the manipulated object, so a small MPM error around the hands flips the judgment. In the second (spatial-relation) case the pose is highly non-canonical, requiring additional reasoning to map the object into the subject's frame. In the third case severe occlusion of both hands produces MPM errors that mislead the model. These cases point to more accurate mesh recovery under occlusion and explicit uncertainty handling as the natural next steps.

\FloatBarrier

\end{document}